%% file: main.tex
\documentclass{article} % For LaTeX2e
\usepackage{iclr2027_conference,times}

\input{math_commands.tex}

\usepackage{hyperref}
\usepackage{url}

\usepackage{times}
\usepackage{amsmath,amssymb,amsthm}
\usepackage{caption}
\usepackage{booktabs}
\usepackage[table]{xcolor}
\usepackage{graphicx}
\usepackage{adjustbox}
\usepackage[expansion=false]{microtype}
\usepackage{multirow}
\usepackage{subcaption}
\usepackage{wrapfig}

\theoremstyle{plain}
\newtheorem{theorem}{Theorem}[section]

\theoremstyle{definition}

\title{Learning Self-Explainable Edge Representations via Compositional Geometry}

\title{Learning Self-Explainable Edge Representations via Compositional Geometry}

\author{
\makebox[\textwidth][c]{%
\textbf{Christian Vestergaard Djurhuus}$^{1}$ \quad
\textbf{Konstantinos Tsirkas}$^{2}$ \quad
\textbf{Sune Lehmann}$^{1,3}$}\\
\makebox[\textwidth][c]{%
\textbf{Nicholas A. Christakis}$^{4}$ \quad
\textbf{Nikolaos Nakis}$^{4}$}\\[6pt]
\makebox[\textwidth][c]{%
$^{1}$Copenhagen Center for Social Data Science, University of Copenhagen}\\
\makebox[\textwidth][c]{%
$^{2}$Department of Statistics and Data Science, Yale University}\\
\makebox[\textwidth][c]{%
$^{3}$DTU Compute, Technical University of Denmark}\\
\makebox[\textwidth][c]{%
$^{4}$Human Nature Lab, Yale University}\\[3pt]
\makebox[\textwidth][c]{%
\texttt{cvd@sodas.ku.dk, nicolaos.nakis@gmail.com}}
}

\iclrfinalcopy

\begin{document}

\maketitle

\begin{abstract}
Representation learning is central to graph machine learning, with link prediction as a central task. However, most graph models represent edges through opaque similarity functions, offering limited insight into how the latent memberships of two nodes combine to produce, or inhibit, a particular interaction. Many networks naturally admit a compositional view, where nodes express soft membership over multiple latent archetypes and edges may arise through different combinations of these memberships. Motivated by this structure, we propose a compositional graph model that learns self-explainable edge representations. Nodes are represented as simplex-valued compositions over learned archetypes, with each archetype defining an edge channel that combines the shared membership of a node pair in that archetype with their Aitchison agreement over the remaining archetypes. The resulting channel values jointly determine the edge probability and, after normalization, form a compositional representation of the edge itself. This yields explanations by construction: the same quantities used for prediction describe how an interaction is allocated across latent archetypes. We establish that these channels retain relational information lost by global membership overlap and full compositional distance, respond predictably to membership perturbations, and support exact counterfactual reasoning through channel restriction. Across link-prediction benchmarks, the model achieves competitive performance against strong graph-learning baselines while enabling new analyses of how latent memberships shape individual interactions. In particular, its compositional structure supports semantic membership interventions and counterfactual studies that probe which latent channels carry individual edge predictions.
\end{abstract}

\input{intro}
\input{related_work}
\input{theory}
\input{experiments}
\input{conclusion}
\input{statements}

\bibliography{iclr2027_conference}
\bibliographystyle{iclr2027_conference}

\appendix
\input{appendix}

\end{document}

%% file: math_commands.tex
\usepackage{amsmath,amsfonts,bm}

\def\eqref#1{equation~\ref{#1}}
\def\1{\bm{1}}

\DeclareMathAlphabet{\mathsfit}{\encodingdefault}{\sfdefault}{m}{sl}
\SetMathAlphabet{\mathsfit}{bold}{\encodingdefault}{\sfdefault}{bx}{n}

%% file: intro.tex
\section{Introduction}
\label{sec:introduction}

Many real-world systems can naturally be represented as graphs, including social networks, communication systems, knowledge networks, and molecular interactions~\citep{hamilton2020graph,DBLP:journals/debu/HamiltonYL17}. Machine learning methods for graph-structured data seek to exploit these relational structures to learn informative representations of entities and their interactions~\citep{chami2022machine}. A central direction in graph representation learning has therefore been to learn expressive representations that preserve information about both node attributes and structural context~\citep{zhou2022network}. More recently, this objective has been extended toward self-explainable representations, in which the learned representation not only supports prediction but also provides an interpretable account of the underlying interaction~\citep{nakis2026aicog}.

A plethora of prior work on graph representation learning has focused on constructing node embeddings that map structural proximity in a graph to geometric proximity in the latent space. Early methods such as DeepWalk~\citep{perozzi2014deepwalk} and node2vec~\citep{grover2016node2vec} learn representations from random walks over graph neighborhoods, while subsequent work has explored alternative architectures, objectives, and latent geometries~\citep{abu2018watch,duong2023deep,nickel2017poincare}. An important family of approaches instead represents nodes through latent group memberships or structural roles, including stochastic block models and their mixed-membership extensions~\citep{HOLLAND1983109,DBLP:journals/jmlr/AiroldiBFX08}, overlapping affiliation models~\citep{bigclam}, and edge-partition formulations~\citep{DBLP:conf/aistats/Zhou15}. These models associate graph connectivity with latent structure, but generally do not provide a component-wise account of how individual latent factors contribute to a particular edge prediction. More recent work addresses link explanation directly by identifying influential neighborhoods, substructures, or connecting paths~\citep{zhu2023selfexplainablegraphneuralnetworks,DBLP:conf/www/Zhang0SAZFS23}. Such explanations characterize the structural evidence supporting a prediction, rather than decomposing the prediction itself into latent interaction components. Recent work~\citep{nakis2026aicog}, introduced self-explainable compositional node representations via Aitchison distance and geometry~\citep{aitch}. Here, we extend this perspective to the interaction itself by constructing a self-explainable edge representation whose archetype-specific components directly determine the prediction and provide an intrinsic decomposition of the edge likelihood.

Compositional geometry provides a natural basis for a self-explainable edge
mechanism. Each node is represented by a simplex-valued composition whose
components encode relative memberships in learned archetypes. Since these
memberships sum to a constant, their information is inherently relative, and
ratios between components are more meaningful than absolute magnitudes.
Aitchison geometry captures this structure through log-ratio
comparisons~\citep{aitch,egoz}. AICoG~\citep{nakis2026aicog} uses this
geometry to learn compositional node representations and predict edges from
their overall Aitchison distance. We instead model the interaction associated
with each archetype separately. For archetype $k$, shared membership measures
how strongly both nodes participate in $k$, while agreement among the ratios
of their remaining memberships captures the compositional context of that
shared participation. These archetype-specific channels enter the edge
likelihood directly, giving each an explicit contribution to the prediction.
The same mechanisms that produce an edge prediction therefore also explain
it, moving self-explainability from individual node representations to their
interaction.

We introduce the Archetypal Compositional Edge model (\textsc{Ace}), in which
each learned archetype defines an interaction channel combining the endpoints'
shared membership in that archetype with their Aitchison agreement over the
complementary composition. The channels sum to the edge odds, while their
normalized values form a compositional representation of the edge itself. Because individual archetypes enter the likelihood explicitly, \textsc{Ace}
breaks the rotational invariance of distance-based latent representations, while permutations of archetype labels remain a symmetry. Our contributions are fourfold.
\textbf{(i)} We introduce an edge representation whose archetype-specific
components directly determine the likelihood and show that complementary
channels retain interaction information not determined by shared membership
and full Aitchison distance alone.
\textbf{(ii)} We characterize targeted membership interventions, proving that
increasing membership in an archetype increases its channel allocation with
explicit bounds.
\textbf{(iii)} We show that the channel allocation exactly determines the
effect of removing any subset of channels, including a smallest removal that
reduces a prediction below a prescribed threshold.
\textbf{(iv)} Across graph benchmarks, \textsc{Ace} remains competitive in
link prediction while recovering more stable archetypes on channel-generated
graphs. On real networks, channel-removal explanations identify
training evidence affecting predictions after refitting,
while membership interventions exhibit theoretically
bounded changes in edge allocations and empirically
redirect predicted links toward targeted topics.

%% file: related_work.tex
\section{Related Work}
\label{sec:related-work}

Graph representation learning has largely focused on node embeddings that
preserve structural information through spectral, random-walk, and
proximity-based objectives
\citep{belkin2001laplacian,perozzi2014deepwalk,grover2016node2vec,tang2015line},
or through neighborhood aggregation in graph neural networks
\citep{DBLP:conf/iclr/KipfW17,hamilton2017inductive,DBLP:conf/iclr/VelickovicCCRLB18}.
For link prediction, endpoint representations are commonly combined through
pairwise features or local structural information
\citep{grover2016node2vec,DBLP:conf/nips/ZhangC18,
DBLP:conf/nips/ZhangLXWJ21}.
A complementary line models connectivity directly through latent memberships,
including stochastic block models, mixed-membership and overlapping
affiliation models, and edge-partition models
\citep{HOLLAND1983109,DBLP:journals/jmlr/AiroldiBFX08,
bigclam,DBLP:conf/aistats/Zhou15}.
Latent distance models instead relate connectivity to geometric proximity
\citep{Hoff01122002}, while HM-LDM combines simplex-constrained memberships
with latent geometry
\citep{nakis2022hmldmhybridmembershiplatentdistance}.
ACE combines membership and geometry at the edge level, with each archetype
defining an interaction that depends on shared membership and geometric
agreement among the remaining memberships. Compositional data are naturally represented through log-ratio geometry
\citep{aitch,egoz}, which has been used for nonlinear prediction and component
influence~\citep{Huang_2023}, association-network inference
\citep{friedman,Kurtz_2015}, and graph-aware distances and convolution
\citep{kalodikis,LU2025102798}.
Most closely related, AICoG learns compositional node representations and
predicts links from their overall Aitchison distance
\citep{nakis2026aicog}. ACE instead resolves this interaction across
archetype-specific channels whose contributions enter the edge likelihood
directly.
Graph explanation methods typically identify supporting subgraphs, paths,
neighbors, or prototypes
\citep{ying2019gnnexplainer,DBLP:conf/nips/LuoCXYZC020,
DBLP:conf/www/Zhang0SAZFS23,Chang_2024,
zhu2023selfexplainablegraphneuralnetworks}.
ACE places the explanation in the latent edge representation itself, so the
same channels that determine the prediction also define its decomposition and
support exact interventions on the fitted model, unlike graph-edit
counterfactual methods such as CF-GNNExplainer
\citep{DBLP:conf/aistats/LucicHTRS22}.

%% file: theory.tex
\section{Proposed Method}
\label{sec:method}

We adopt an interaction-level view of interpretability.
Each node is represented by a composition over $K$ learned archetypes, and
channel $k$ combines the endpoints' shared membership in archetype $k$ with
agreement between their complementary subcompositions.
The channel values jointly determine the edge probability, while their
normalized values, conditional on an edge, define its allocation across
archetypes.
Because the same channels also determine the effect of channel removal, this
allocation forms a self-explainable edge representation intrinsic to the
prediction.

\textbf{Preliminaries.}
Let $\mathcal{G}=(V,E)$ be a simple undirected graph with node set
$V=[N]$ and adjacency matrix $\bm{Y}\in\{0,1\}^{N\times N}$, where
$\bm{Y}_{ij}=\bm{Y}_{ji}$ and $\bm{Y}_{ii}=0$.
For any positive integer $r$, let $[r]=\{1,\ldots,r\}$, and define the set
of unordered node pairs
$\mathcal{P}=\{(i,j):1\leq i<j\leq N\}$.
For $(i,j)\in\mathcal{P}$, $Y_{ij}=(\bm{Y})_{ij}$ denotes the corresponding
edge indicator.
Bold uppercase and lowercase symbols denote matrices and vectors,
respectively, while non-bold symbols denote scalars.
All vectors are columns, and $\bm{1}_r$ and $\bm{0}_r$ denote the
$r$-dimensional vectors of ones and zeros.
Logarithms and exponentials act componentwise, and all logarithms are natural. 

\begin{figure}[t]
    \centering
    \includegraphics[width=1.0\linewidth]{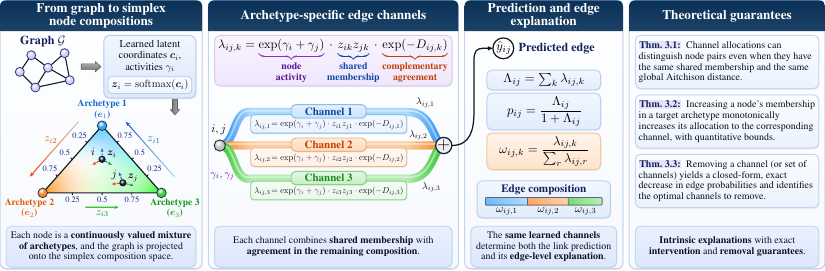}
    \caption{\textbf{Overview of \textsc{Ace}.}
Each node has a composition over $K$ learned archetypes.
For pair $(i,j)$, channel $k$ combines node activity, shared membership
$z_{ik}z_{jk}$, and Aitchison agreement over the complementary
subcompositions obtained by removing $k$ and reclosing. The channels sum to the edge odds, while their normalized strengths
$\omega_{ij,k}=\lambda_{ij,k}/\sum_r\lambda_{ij,r}$
form the compositional edge representation.}
    \label{fig:overview}
\end{figure}

\textbf{Compositional Nodes.}
For a positive integer $r$ and fixed $K\geq3$, the simplex and closure are
\[
\mathcal S^{r-1}
=\{\bm z\in\mathbb R_{>0}^{r}:\bm 1_r^\top\bm z=1\},
\qquad
\mathcal C(\bm v)=\frac{\bm v}{\sum_{k=1}^{r}v_k},
\quad \bm v\in\mathbb R_{>0}^{r}.
\]
Node $i$ has a composition
$\bm z_i=(z_{i1},\ldots,z_{iK})^\top\in\mathcal S^{K-1}$,
where $z_{ik}$ is its relative membership in archetype $k$.
These compositions form the rows of the node-membership matrix
\begin{equation}
\bm Z=[\bm z_1\ \cdots\ \bm z_N]^\top
\in\mathbb R_{>0}^{N\times K},
\qquad
Z_{ik}=z_{ik},
\quad
\bm Z\bm 1_K=\bm 1_N.
\label{eq:node-matrices}
\end{equation}
Each node therefore has one $K$-part composition with intrinsic dimension
$D:=K-1$, or equivalently $K=D+1$. We use $K$ for both the number of
archetypes and edge channels.
Node $i$ also has an activity $\gamma_i\in\mathbb R$, collected in
$\bm\gamma=(\gamma_1,\ldots,\gamma_N)^\top\in\mathbb R^N$.

Aitchison geometry compares membership ratios
\citep{aitch}. The centred log-ratio transform (CLR) is
$\operatorname{clr}(\bm z)=\log\bm z-
(\bm 1_r^\top\log\bm z)\bm 1_r/r$.
For $\bm x,\bm y\in\mathcal S^{r-1}$, the Aitchison
distance satisfies
\begin{equation}
d_A(\bm x,\bm y)^2
=\|\operatorname{clr}(\bm x)-\operatorname{clr}(\bm y)\|_2^2
=\frac1r\sum_{1\leq k<\ell\leq r}
\left(\log\frac{x_k}{x_\ell}
-\log\frac{y_k}{y_\ell}\right)^2,
\label{eq:aitchison}
\end{equation}
where $\|\cdot\|_2$ is the Euclidean norm.
Thus distance measures disagreement between the endpoints' relative profiles.
For node $i$, the CLR coordinates are
$\bm c_i=\operatorname{clr}(\bm z_i)\in\mathbb R^K$.
These vectors form the rows of the matrix
$
\bm C=[\bm c_1\ \cdots\ \bm c_N]^\top
\in\mathbb R^{N\times K},
\quad
C_{ik}=c_{ik},
\quad
\bm C\bm 1_K=\bm 0_N.
$
Each vector satisfies $\bm 1_K^\top\bm c_i=0$ and
$\bm z_i=\operatorname{softmax}(\bm c_i)$, where
$\operatorname{softmax}(\bm v)_k
=e^{v_k}/\sum_{\ell=1}^{r}e^{v_\ell}$ for
$\bm v\in\mathbb R^r$.

The CLR transform is a bijective isometry onto
$H_r=\{\bm c\in\mathbb R^r:\bm 1_r^\top\bm c=0\}$, which for $r=K$
has intrinsic dimension $D=K-1$.
Alternative log-ratio representations include the isometric log-ratio (ILR)
transform, which uses $D$ orthonormal coordinates in $\mathbb R^D$
~\citep{egoz}, and the additive log-ratio (ALR) transform, which depends on a
chosen reference component
~\citep{greenacre2023a}.
We use CLR because it preserves the Aitchison geometry while retaining one
coordinate per archetype, aligning directly with the $K$ edge channels (see also Appendix~\ref{app:geometry}).

We denote the overall parameter vector as
$
\bm\theta =\big(\operatorname{vec}(\bm C)^\top,\bm\gamma^\top\big)^\top
\in\mathbb R^{NK+N},
\quad
\bm C\bm 1_K=\bm 0_N
$.

\textbf{Channels as Edge Mechanisms.}
Channel $k$ combines shared membership in archetype $k$ with agreement among
the ratios of the remaining archetypes. We use a different complement distance for each channel,
since a single global-distance factor would cancel when the channel
values are normalized. For $\mathbf x,\mathbf y\in\mathcal S^{K-1}$,
$\mathbf x_{-k}$ denotes $\mathbf x$ with part $k$ removed.
The complement distance and channel value are
\begin{equation}
D_k(\mathbf x,\mathbf y)
=d_A\!\left(\mathcal C(\mathbf x_{-k}),\mathcal C(\mathbf y_{-k})\right),
\qquad
M_k(\mathbf x,\mathbf y)=x_k y_k e^{-D_k(\mathbf x,\mathbf y)}.
\label{eq:mechanism}
\end{equation}
The product $x_ky_k$ measures shared membership, while $e^{-D_k}$ measures
agreement between the complementary subcompositions.
Each complement has $K-1=D$ parts and intrinsic dimension $D-1$.
Removing $k$ and reclosing preserves every ratio among the retained parts, so
$D_k$ depends only on how the endpoints compare across the other archetypes.
The two factors therefore capture distinct aspects of the interaction. For a node pair, the distance is $D_{ij,k}=D_k(\mathbf z_i,\mathbf z_j)$, yielding
$
\lambda_{ij,k}
=e^{\gamma_i+\gamma_j}M_k(\mathbf z_i,\mathbf z_j)
=e^{\gamma_i+\gamma_j}z_{ik}z_{jk}e^{-D_{ij,k}},
\: k\in[K].
$
The activity factor scales all channels equally and therefore affects only
their absolute scale. Because the graph is undirected, the channel is symmetric
in its endpoints. The channel also admits a positive-semidefinite kernel
interpretation, with shared membership acting as a rank-one kernel and the
complement term as a Laplacian kernel in Aitchison coordinates. The CLR difference is $\mathbf b_{ij}=\mathbf c_i-\mathbf c_j$, with $k$th
coordinate $b_{ij,k}$. The complement distances have the closed form
$
D_{ij,k}^2
=\|\mathbf b_{ij}\|_2^2-\frac{K}{K-1}b_{ij,k}^2\geq0.
$
Thus, all $K$ complement distances can be computed in $O(K)$ time per pair.
For a fixed pair, a larger $|b_{ij,k}|$ means that removing archetype $k$
removes more of the compositional disagreement, resulting in a smaller
complement distance.
This ordering concerns only the complement term. The full channel also
depends on the shared membership $z_{ik}z_{jk}$
(see also Appendix~\ref{app:geometry}).

\textbf{Likelihood and allocation.}
The channel values form the vector
$\boldsymbol\lambda_{ij}=(\lambda_{ij,1},\ldots,\lambda_{ij,K})^\top$,
with total odds $\Lambda_{ij}=\mathbf1_K^\top\boldsymbol\lambda_{ij}$.
The categorical variable $T_{ij}\in\{0,1,\ldots,K\}$ encodes the edge assignment,
where zero denotes no edge and $k>0$ an edge assigned to channel $k$.
Assignments at distinct pairs are conditionally independent, with
$
\mathbb P(T_{ij}=0)=\frac1{1+\Lambda_{ij}},
$ and 
$
\mathbb P(T_{ij}=k)=\frac{\lambda_{ij,k}}{1+\Lambda_{ij}},
\quad k\in[K].
$
The observed variable is $Y_{ij}=\mathbf1\{T_{ij}>0\}$.
Marginalising the assignment gives
\begin{equation}
p_{ij}:=\mathbb P(Y_{ij}=1)=\frac{\Lambda_{ij}}{1+\Lambda_{ij}},
\qquad
\lambda_{ij,k}
=\frac{\mathbb P(T_{ij}=k)}{\mathbb P(T_{ij}=0)}.
\label{eq:likelihood}
\end{equation}
Thus, $\lambda_{ij,k}$ is the odds of channel $k$ relative to no edge and
$\Lambda_{ij}$ is the total edge odds. The edge representation is the composition
$\boldsymbol\omega(i,j):=(\omega_1(i,j),\ldots,\omega_K(i,j))^\top
\in\mathcal S^{K-1}$, with
\begin{equation}
\omega_k(i,j)
:=\mathbb P(T_{ij}=k\mid Y_{ij}=1)
=\frac{\lambda_{ij,k}}{\Lambda_{ij}},
\qquad
\pi_{ij,k}:=\mathbb P(T_{ij}=k)=p_{ij}\omega_k(i,j).
\label{eq:allocation}
\end{equation}
Since $T_{ij}=k$ with $k>0$ implies $Y_{ij}=1$, Bayes' rule gives
\[
\mathbb P(T_{ij}=k\mid Y_{ij}=1)
=
\frac{\mathbb P(T_{ij}=k)}{\mathbb P(Y_{ij}=1)}
=
\frac{\lambda_{ij,k}}{\Lambda_{ij}}.
\]
Thus, $\boldsymbol\omega_{ij}$ allocates an observed edge across channels,
while $\boldsymbol\pi_{ij}$ retains the absolute probability scale and
satisfies $\mathbf1_K^\top\boldsymbol\pi_{ij}=p_{ij}$.
Each channel can therefore be read through its shared membership
$z_{ik}z_{jk}$, complement distance $D_{ij,k}$, allocation
$\omega_k(i,j)$, and probability contribution $\pi_{ij,k}$.
Because activity scales all channels equally, it cancels from
$\boldsymbol\omega_{ij}$ and affects only the absolute quantities
$p_{ij}$ and $\boldsymbol\pi_{ij}$.
The relative allocation between channels $k$ and $\ell$ satisfies
$
\log\frac{\omega_{k}(i,j)}{\omega_{\ell}(i,j)}
=
\log\frac{z_{ik}z_{jk}}{z_{i\ell}z_{j\ell}}
-(D_{ij,k}-D_{ij,\ell}),
\quad k,\ell\in[K].
$
Thus, the relative contribution of two channels separates exactly into
shared membership and complementary agreement.

\textbf{Information supplied by the complement.}
The Hadamard product is a standard dyadic feature
\citep{grover2016node2vec}.
Its closure is $\mathbf q_{ij}=\mathcal C(\mathbf z_i\circ\mathbf z_j)$,
where $\circ$ denotes componentwise multiplication.
A common full-distance penalty in every channel would cancel from
\eqref{eq:allocation}, giving $\boldsymbol\omega_{ij}=\mathbf q_{ij}$.
Complement distances let disagreement change the allocation itself. Theorem~\ref{thm:separation} shows that this can happen
even for pairs with identical Hadamard products and full Aitchison distance.

\begin{theorem}[Pairs distinguished by complement channels]
\label{thm:separation}
For every $K\geq 3$, there exist
\(
\mathbf x,\mathbf y,\widetilde{\mathbf x},\widetilde{\mathbf y}
\in \mathcal S^{K-1}
\)
with identical
Hadamard products and identical Aitchison distances, i.e. 
\(
\mathbf x\circ\mathbf y
=
\widetilde{\mathbf x}\circ\widetilde{\mathbf y},
\) and \(
d_A(\mathbf x,\mathbf y)
=
d_A(\widetilde{\mathbf x},\widetilde{\mathbf y}),
\)
but 
\(
\boldsymbol\omega(\mathbf x,\mathbf y)
\neq
\boldsymbol\omega(\widetilde{\mathbf x},\widetilde{\mathbf y}).
\)
\end{theorem}

The theorem establishes that the explanation retains information about
which parts account for the endpoint difference after shared membership and
total distance have been fixed (proof in Appendix~\ref{app:separation}). For $K\geq3$, the channel sum
$F(\mathbf x,\mathbf y)=\sum_{k=1}^K M_k(\mathbf x,\mathbf y)$,
its log-odds $\log F$, and its induced probability $F/(1+F)$
admit no exact finite-dimensional bilinear representation over the
simplex, even with arbitrary nonlinear node transformations and
additive node-specific terms.
Thus, fixing the number of explanation channels does not restrict
\textsc{Ace} to a finite-dimensional bilinear interaction (proof and details in
Appendix~\ref{app:bilinear}).

\textbf{Response to membership interventions.}
An interpretable edge representation should respond predictably when a node's
association with a particular archetype is deliberately changed. We therefore
consider a targeted compositional intervention that increases the relative
membership of one endpoint in archetype $k$ while preserving the ratios among
all remaining archetypes. Because this perturbation also changes competing
complement distances, it is not immediate that channel $k$ should gain
explanatory mass. The following result shows that it necessarily does.

The endpoints $\mathbf x,\mathbf y\in\mathcal S^{K-1}$, channel
$k\in[K]$, and activities are fixed. With $\mathbf e_k$ denoting the $k$th standard
basis vector in $\mathbb R^K$, a perturbation of the first endpoint is
\begin{equation}
\mathbf x(t)
=
\mathcal C\!\left(\mathbf x\circ\exp(t\mathbf e_k)\right),
\qquad t\in\mathbb R.
\label{eq:membership-perturbation}
\end{equation}
This multiplies $x_k/x_\ell$ by $e^t$ for every $\ell\ne k$ and
preserves the ratios among the remaining parts. The resulting allocation is $\omega_k(t)$,
obtained from~\eqref{eq:allocation}
at endpoints $\mathbf x(t),\mathbf y$. The bound below uses
$\kappa_K=\sqrt{(K-2)/(K-1)}$ and the allocation log-odds
$
L_k(t)=\log\frac{\omega_k(t)}{1-\omega_k(t)}.
$

\begin{theorem}[Monotone channel allocation]
\label{thm:membership-response}
For the channel allocation defined by~\eqref{eq:mechanism} and for every
$t_1,t_2\in\mathbb R$ with $t_2>t_1$,
\begin{equation}
(1-\kappa_K)(t_2-t_1)
\leq L_k(t_2)-L_k(t_1)
\leq (1+\kappa_K)(t_2-t_1).
\label{eq:membership-response}
\end{equation}
In particular, $\omega_k(t)$ is strictly increasing in $t$.
\end{theorem}

Theorem~\ref{thm:membership-response} gives the edge representation a
directionally consistent response to targeted membership interventions:
increasing relative membership in archetype $k$ necessarily increases the
share of the explanation assigned to channel $k$, even though the competing
complement distances also change. This provides a controlled way to probe how
changes in a node's latent composition reshape its interactions. The guarantee
concerns the relative channel allocation; the total edge probability may still
increase or decrease because all channels contribute to it. The bounds also quantify how large an intervention is required to obtain a
desired explanatory allocation. For a target $\omega_k(0)<w_\star<1$, the
required increase in allocation log-odds is
$
\Delta_\star
=
\log\frac{w_\star}{1-w_\star}-L_k(0)>0.
$
There is a unique $t_\star>0$ satisfying
$\omega_k(t_\star)=w_\star$, and
\begin{equation}
\frac{\Delta_\star}{1+\kappa_K}
\leq t_\star
\leq
\frac{\Delta_\star}{1-\kappa_K}.
\label{eq:membership-target}
\end{equation}
Hence the theorem not only fixes the direction of the response, but also
bounds the perturbation needed to attain a prescribed channel allocation.
The corresponding Aitchison change is
$
d_A(\mathbf x(t_\star),\mathbf x)
=
t_\star\sqrt{(K-1)/K}.
$
It is the smallest change attaining the target along the specified
one-archetype perturbation path (see
Appendix~\ref{app:membership-response} for the proof).

\textbf{Explanations by Channel Removal.} Channel removal provides an intervention on the fitted edge mechanism: it
asks which archetype-specific channels support a prediction and how much the
prediction would change if selected channels were disabled. For
$S\subseteq[K]$, removal sets $\lambda_{ij,k}$ to zero for $k\in S$ while
holding every other channel value fixed, yielding the probability
$p_{ij}^{(-S)}$. The original $K$-part node compositions and
$\boldsymbol\theta$ remain fixed. This leads to two natural questions. Given a budget of $r$ removals, which
$r$ channels produce the largest decrease in edge probability? Conversely,
given a target probability $p_\star$, what is the smallest set of channels
whose removal reduces the prediction below that target? The following result
answers both questions exactly from the fitted channel allocation.

\begin{theorem}[Exact and optimal channel removal]
\label{thm:removal}
Fix a node pair $(i,j)\in\mathcal P$. For $S\subseteq[K]$, define
$
W_{ij}(S)=\sum_{k\in S}\omega_k(i,j).
$ Then,
\begin{equation}
p_{ij}^{(-S)}
=
\frac{p_{ij}(1-W_{ij}(S))}
{1-p_{ij}W_{ij}(S)},
\qquad
p_{ij}-p_{ij}^{(-S)}
=
\frac{p_{ij}(1-p_{ij})W_{ij}(S)}
{1-p_{ij}W_{ij}(S)}.
\label{eq:removal}
\end{equation}
Moreover, let
$
\omega_{(1)}(i,j)\geq\cdots\geq\omega_{(K)}(i,j)
$
denote the channel allocations in nonincreasing order, with ties ordered
arbitrarily. For every $r\in\{0,\ldots,K\}$, among all subsets
$S\subseteq[K]$ with $|S|=r$, the decrease
$p_{ij}-p_{ij}^{(-S)}$ is maximized by removing channels corresponding
to $\omega_{(1)}(i,j),\ldots,\omega_{(r)}(i,j)$.

Finally, for any target $0<p_\star<p_{ij}$, the minimum number of channels whose removal yields $p_{ij}^{(-S)}\leq p_\star$ is
\begin{equation}
r_\star=
\min\{
r\in[K]:
\sum_{k=1}^r\omega_{(k)}(i,j)
\geq
\frac{p_{ij}-p_\star}
{p_{ij}(1-p_\star)}
\}.
\label{eq:minimal-removal}
\end{equation}
\end{theorem}

Theorem~\ref{thm:removal} gives the channel allocation an operational
interpretation. For a fixed removal budget, the largest allocations identify
the channels whose removal causes the greatest decrease in the fitted edge
probability. For a target $p_\star$, the ordered prefix satisfying~\eqref{eq:minimal-removal} gives a smallest channel set that reduces
the prediction to that level. Thus, $(p_{ij},\boldsymbol\omega_{ij})$
determines both the effect of any channel removal and a minimal
counterfactual explanation, requiring only $O(K\log K)$ sorting.

For a proper subset $S$, the retained channels have conditional allocation
$\omega_k^{(-S)}=\omega_k/(1-W_S)$ for $k\notin S$. Removing all channels
gives probability zero, for which a conditional allocation given an edge is
undefined. We provide the proof and the rule for partial attenuation in Appendix~\ref{app:removal}. The probability contribution $\pi_k$ and the effect of removing channel $k$
are not the same quantity. Removing a single channel changes the edge
probability by $(1-p)\pi_k/(1-\pi_k)$ because the remaining channels are
renormalized. This intervention sets the selected channel to zero while
leaving the learned node compositions fixed. It therefore differs from
removing an archetype from the compositions, which would also change the
complement distances of the remaining channels. We interpret channel removal
as a counterfactual of the fitted model rather than a causal intervention on
the observed graph. The channel allocation also has a local differential interpretation:
$
\frac{\partial\,\operatorname{logit}(p)}
{\partial\log\lambda_k}
=
\omega_k,$ and $
\:
\frac{\partial p}{\partial\log\lambda_k}
=
p(1-p)\omega_k.
$
Thus, $\omega_k$ is also the first-order influence of channel $k$ on the
edge log-odds, complementing the finite channel-removal interpretation above.
The derivation and corresponding sensitivity to complement distances are given
in Appendix~\ref{app:sensitivity}.

\textbf{Identifiability of the archetypes.}
Latent-distance models are invariant to rotations of the latent coordinates:
if predictions depend only on $\|\mathbf c_i-\mathbf c_j\|_2$, then
$\mathbf c_i\mapsto\mathbf Q\mathbf c_i$ leaves the likelihood unchanged.
This is harmless for prediction, but problematic for archetype-level
explanations, since a rotation mixes the coordinates and changes what
``archetype $k$'' represents.
\textsc{Ace} breaks this general rotational invariance
because both $z_{ik}z_{jk}$ and
$D_{ij,k}^2=\|\mathbf b_{ij}\|_2^2-\tfrac{K}{K-1}b_{ij,k}^2$
refer explicitly to coordinate $k$; a general rotation therefore changes the
channel values and generally changes the likelihood. A common permutation of archetype labels still leaves the likelihood
unchanged, as in mixed-membership models
\citep{nmf4,nmf5,nakis2022hmldmhybridmembershiplatentdistance}, since unlabeled archetypes have no
intrinsic ordering. Breaking rotational symmetry does not, however,
establish global identifiability modulo permutation. \textsc{Ace} thereby combines the predictive geometry of latent-distance
modeling with coordinate-specific interaction mechanisms,
while additionally providing an explicit channel decomposition
of each edge prediction.

\textbf{Training and complexity.} Let $\mathcal E_{\mathrm{tr}}\subset\mathcal P$ denote the $m$ observed
training edges and let
$\mathcal E_0=\mathcal P\setminus\mathcal E_{\mathrm{tr}}$ denote the
$U=\binom{N}{2}-m$ training non-edges. We define an unbiased case-control scalable estimator of the loss. Each update uses all $m$ training edges together with a multiset
$\mathcal B$ of $B$ non-edges drawn independently and uniformly from
$\mathcal E_0$. We optimize an unbiased case-control estimator using all training edges and
uniformly sampled non-edges,
\[
\widehat{\mathcal L}(\bm\theta;\mathcal B)
=
-\frac{1}{m}
\left[
\sum_{(i,j)\in\mathcal E_{\mathrm{tr}}}\log p_{ij}
+
\frac{U}{B}
\sum_{(i,j)\in\mathcal B}\log(1-p_{ij})
\right]
+
\frac{1}{m}\left(\frac{\|\bm C\|_F^2}{2s_c^2}
+
\frac{\|\bm g\|_2^2}{2s_g^2}
+
\frac{w_\beta(\beta-\mu_\beta)^2}{2s_\beta^2}\right)
,
\label{eq:training-loss}
\]
where we introduce regularization on both the compositional coordinates and node activities via $
\bar\gamma=\frac{1}{N}\sum_{i=1}^N\gamma_i,\;
\bm g=\bm\gamma-\bar\gamma\bm 1_N,\;
\beta=2\bar\gamma$ (see also Appendix~\ref{app:training}).
The resulting cost is $O((N+m+B)K)$ per update and $O((N+m)K)$ for
$B=O(m)$.

%% file: experiments.tex
\section{Results \& Discussion}
\label{sec:results}
 
We evaluate \textsc{Ace} on five networks following \citet{nakis2026aicog}: the citation network \textsl{Cora} \citep{cora}, and the coauthorship networks \textsl{DBLP}, \textsl{AstroPh}, \textsl{GrQc}, and \textsl{HepTh} \citep{dblp,leskovec2007graph}. The baselines span Euclidean embeddings (\textsc{Node2Vec} \citep{grover2016node2vec}, \textsc{Role2Vec} \citep{DBLP:journals/tkde/AhmedRLWZKE22}), matrix factorisation (\textsc{NetMF} \citep{netmf}), mixed-membership models (\textsc{MMSBM} \citep{DBLP:journals/jmlr/AiroldiBFX08}, \textsc{MNMF} \citep{MNMF}) and simplex-based latent distance models (\textsc{Slim-Raa} \citep{pmlr-v206-nakis23a}, \textsc{HM-LDM} \citep{nakis2022hmldmhybridmembershiplatentdistance}, \textsc{AICoG} \citep{nakis2026aicog}). We add a degree-corrected \textsc{MMSBM} (\textsc{DC-MMSBM}) with node activities and \textsc{Ace}'s logistic link as the block-model comparison for the explanation experiments. All methods share splits and representation sizes $D\in\{8,16,32,64\}$, with $K=D+1$ for simplex-based models (details in Appendix~\ref{app:experimental_details}). We omit GNN baselines as our setting is featureless and unsupervised,
where message passing underperforms without auxiliary features \citep{DBLP:conf/log/NikolentzosCV24}. For completeness, we also report node-classification results in
Appendix~\ref{app:node_classification}.

\begin{wraptable}{r}{0.57\textwidth}
\vspace{0pt}
\centering
\scriptsize
\setlength{\tabcolsep}{2.5pt}
\renewcommand{\arraystretch}{0.92}

\caption{Synthetic recovery ($N=5000$, $K=4$, mean degree 16; mean$\pm$sd
over five graphs). Aligned $\ell_1$ uses the best orthogonal map.
Restart denotes BNMI across restarts. Bold marks the best result (see also Appendix~\ref{app:synthetic}). }
\label{tab:synth-main}

\resizebox{\linewidth}{!}{%
\begin{tabular}{llcccc}
\toprule
Generator & Model &
$\ell_1\!\downarrow$ &
Aligned $\ell_1\!\downarrow$ &
BNMI $\uparrow$ &
Restart $\uparrow$ \\
\midrule
Channel
 & \textsc{Ace}      & \textbf{.507}{\scriptsize$\pm$.036}
            & \textbf{.459}{\scriptsize$\pm$.008}
            & \textbf{.607}{\scriptsize$\pm$.020}
            & \textbf{.723}{\scriptsize$\pm$.039} \\
 & AICoG    & .785{\scriptsize$\pm$.203}
            & .512{\scriptsize$\pm$.009}
            & .494{\scriptsize$\pm$.061}
            & .609{\scriptsize$\pm$.022} \\
 & DC-MMSBM & .983{\scriptsize$\pm$.038}
            & .928{\scriptsize$\pm$.031}
            & .300{\scriptsize$\pm$.027}
            & .229{\scriptsize$\pm$.043} \\
\midrule
Distance
 & \textsc{Ace}      & .613{\scriptsize$\pm$.090}
            & \textbf{.497}{\scriptsize$\pm$.007}
            & .536{\scriptsize$\pm$.024}
            & \textbf{.661}{\scriptsize$\pm$.015} \\
 & AICoG    & .786{\scriptsize$\pm$.152}
            & .509{\scriptsize$\pm$.003}
            & .470{\scriptsize$\pm$.044}
            & .590{\scriptsize$\pm$.018} \\
 & DC-MMSBM & 1.004{\scriptsize$\pm$.071}
            & .938{\scriptsize$\pm$.068}
            & .248{\scriptsize$\pm$.028}
            & .191{\scriptsize$\pm$.048} \\
\bottomrule
\end{tabular}%
}

\vspace{-6pt}
\end{wraptable}
\textbf{Recovery and identifiability.}
We evaluate whether the learned archetypes can be recovered consistently by
generating graphs from the \textsc{Ace} channel likelihood and the
\textsc{AICoG} distance likelihood, then fitting \textsc{Ace},
\textsc{AICoG}, and \textsc{DC-MMSBM}
(Table~\ref{tab:synth-main}).
On channel-generated graphs, \textsc{Ace} achieves the lowest membership
error ($0.51$ versus $0.79$ and $0.98$) and the highest agreement across
restarts (BNMI $0.72$ versus $0.61$ and $0.23$).
After orthogonal alignment, the error of \textsc{AICoG} drops to $0.51$,
while that of \textsc{Ace} changes only from $0.51$ to $0.46$, consistent
with the rotational invariance of the distance likelihood, which \textsc{Ace}'s channel likelihood does not share.
On distance-generated graphs, the two models recover the planted structure
similarly after alignment, $0.50$ and $0.51$.

\begin{table}[t]
\centering
\caption{Link prediction, AUC-ROC (mean of five runs). Bold: best; underline: second best. }
\label{tab:lp}
\setlength{\tabcolsep}{3.2pt}
\resizebox{1\textwidth}{!}{%
\begin{tabular}{l
    cccc
    >{\columncolor{gray!12}}c
    >{\columncolor{gray!12}}c
    >{\columncolor{gray!12}}c
    >{\columncolor{gray!12}}c
    cccc
    >{\columncolor{gray!12}}c
    >{\columncolor{gray!12}}c
    >{\columncolor{gray!12}}c
    >{\columncolor{gray!12}}c
    cccc}
\toprule
 & \multicolumn{4}{c}{\textsl{AstroPh}} & \multicolumn{4}{c}{\textsl{GrQc}} & \multicolumn{4}{c}{\textsl{HepTh}} & \multicolumn{4}{c}{\textsl{Cora}} & \multicolumn{4}{c}{\textsl{DBLP}} \\
\cmidrule(lr){2-5}\cmidrule(lr){6-9}\cmidrule(lr){10-13}\cmidrule(lr){14-17}\cmidrule(lr){18-21}
Dimension ($D$) & 8 & 16 & 32 & 64 & 8 & 16 & 32 & 64 & 8 & 16 & 32 & 64 & 8 & 16 & 32 & 64 & 8 & 16 & 32 & 64 \\
\midrule
\textsc{Node2Vec} & .943 & .954 & .961 & .962 & .928 & .932 & .937 & .936 & .879 & .882 & .888 & .892 & .761 & .760 & .766 & .777 & .920 & .923 & .931 & .941 \\
\textsc{Role2Vec} & .957 & .969 & .970 & .965 & .927 & .936 & .934 & .934 & .897 & .907 & .902 & .895 & .769 & .767 & .759 & .752 & .940 & .952 & .943 & .944 \\
\textsc{NetMF} & .904 & .928 & .946 & .955 & .835 & .882 & .882 & .883 & .778 & .797 & .802 & .793 & .698 & .675 & .674 & .654 & .791 & .817 & .829 & .842 \\
\midrule
\textsc{Slim-Raa} & \underline{.965} & .970 & .969 & .969 & .940 & .943 & .947 & .949 & .902 & .914 & .919 & .920 & .797 & .782 & .784 & .789 & \underline{.953} & \underline{.959} & \underline{.961} & \underline{.962} \\
\textsc{MMSBM} & .886 & .897 & .907 & .913 & .813 & .814 & .806 & .817 & .773 & .756 & .751 & .757 & .667 & .679 & .667 & .659 & .779 & .776 & .780 & .777 \\
\textsc{DC-MMSBM} & .918 & .906 & .904 & .896 & .883 & .910 & .909 & .892 & .809 & .813 & .799 & .794 & .792 & .810 & .816 & .792 & .816 & .785 & .760 & .753 \\
\textsc{MNMF} & .877 & .916 & .938 & .954 & .881 & .905 & .918 & .918 & .810 & .844 & .864 & .875 & .694 & .718 & .700 & .680 & .859 & .898 & .919 & .931 \\
\textsc{HM-LDM} & .940 & .941 & .944 & .950 & .937 & .939 & .940 & .944 & .876 & .876 & .882 & .886 & .808 & .809 & .800 & .806 & .890 & .876 & .891 & .921 \\
\textsc{AICoG} & \underline{.965} & \underline{.972} & \underline{.975} & \underline{.976} & \textbf{.953} & \textbf{.958} & \textbf{.961} & \underline{.961} & \underline{.911} & \underline{.927} & \underline{.928} & \underline{.929} & \textbf{.837} & \textbf{.846} & \textbf{.850} & \textbf{.851} & .949 & .958 & \underline{.961} & \underline{.962} \\
\midrule
\textsc{Ace} & \textbf{.975} & \textbf{.982} & \textbf{.986} & \textbf{.987} & \textbf{.953} & \textbf{.958} & \underline{.960} & \textbf{.962} & \textbf{.920} & \textbf{.928} & \textbf{.933} & \textbf{.935} & \underline{.825} & \underline{.826} & \underline{.835} & \underline{.834} & \textbf{.962} & \textbf{.967} & \textbf{.969} & \textbf{.970} \\
\bottomrule
\end{tabular}}
\end{table}
 
\textbf{Link prediction.}
Following \citet{perozzi2014deepwalk,DBLP:journals/tkde/NakisCLM24},
we remove $50\%$ of edges while preserving connectivity and pair them with an
equal number of sampled non-edges. Models are trained on the residual graph and
evaluated over five runs for $D\in\{8,16,32,64\}$. Embedding baselines use the
standard binary operators of \citet{grover2016node2vec} with an
$L_2$-regularized logistic classifier, while likelihood-based models score
links directly. Table~\ref{tab:lp} reports mean AUC-ROC, with standard errors (on the order of $10^{-3}$) omitted for clarity.
\textsc{Ace} ranks first or second in every setting, with the best or tied-best
performance on \textsl{AstroPh}, \textsl{GrQc}, \textsl{HepTh}, and
\textsl{DBLP} in all but one configuration, while \textsc{AICoG} performs
best on \textsl{Cora}. Strong performance is retained while \textsc{Ace}'s channel likelihood breaks the rotational
invariance of distance-based models.

\begin{figure}[t]
\centering
\captionsetup{font=footnotesize,skip=2pt}

% Figure 2: Channel removal
\begin{subfigure}[b]{0.27\linewidth}
    \centering
    \includegraphics[width=\linewidth]
    {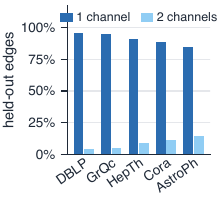}
    \caption{halving $p$}
\end{subfigure}\hfill
\begin{subfigure}[b]{0.27\linewidth}
    \centering
    \includegraphics[width=\linewidth]
    {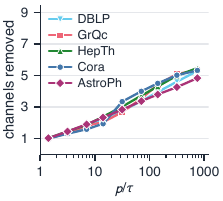}
    \caption{falling below $\tau$}
\end{subfigure}\hfill
\begin{subfigure}[b]{0.43\linewidth}
    \centering
    \includegraphics[width=\linewidth]
    {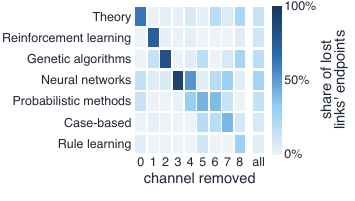}
    \caption{topics of lost links}
\end{subfigure}

\caption{Channel removal ($K=9$).
(a) Held-out edges whose probability is halved by removing one or two
channels.
(b) Channels required to reduce a prediction below $\tau$, by
confidence $p/\tau$.
(c) Ground-truth topics of Cora links lost after removing each channel.}
\label{fig:explanations}

\vspace{3pt}

% Figure 3: Refitting and membership interventions
\setcounter{subfigure}{0}

\begin{minipage}[t]{0.585\linewidth}
    \vspace{0pt}
    \centering

    \begin{subfigure}[b]{0.345\linewidth}
        \centering
        \includegraphics[width=\linewidth]
        {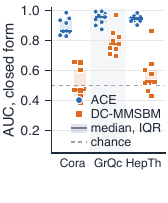}
        \caption{closed form vs.\ refit}
    \end{subfigure}\hfill
    \begin{subfigure}[b]{0.32\linewidth}
        \centering
        \includegraphics[width=\linewidth]
        {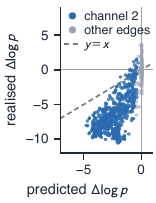}
        \caption{\textsc{Ace}, channel 2}
    \end{subfigure}\hfill
    \begin{subfigure}[b]{0.32\linewidth}
        \centering
        \includegraphics[width=\linewidth]
        {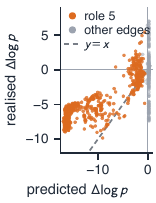}
        \caption{\textsc{DC-MMSBM}, role 5}
    \end{subfigure}
\end{minipage}
\hfill
\begin{minipage}[t]{0.40\linewidth}
    \vspace{0pt}
    \centering

    \begin{subfigure}[b]{0.495\linewidth}
        \centering
        \includegraphics[width=\linewidth]
        {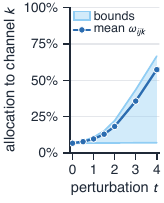}
        \caption{existing links}
    \end{subfigure}\hfill
    \begin{subfigure}[b]{0.495\linewidth}
        \centering
        \includegraphics[width=\linewidth]
        {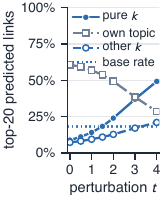}
        \caption{predicted links}
    \end{subfigure}
\end{minipage}

\caption{\textbf{Counterfactuals against refitting and membership interventions.}
(a) AUC for identifying the 10\% of held-out edges most affected by
refitting, with one point per channel or role and median and quartiles.
(b,c) Predicted versus realised changes on GrQc for the median-AUC
\textsc{Ace} channel and \textsc{DC-MMSBM} role.
(d) Existing-link allocations on Cora with
Theorem~\ref{thm:membership-response} bounds.
(e) Targeted-topic shares among the top-20 predicted new links for
topic-pure and other archetypes, with base rates and the node's
original-topic share.}
\label{fig:refit}
\label{fig:interventions}

\end{figure}

\textbf{Edge-mechanism ablation.} We show that ACE's complementary channel mechanism
preserves competitive predictive performance while producing
distinct, more structurally constrained latent representations
and edge explanations. We compare four mechanisms within the same training pipeline: shared membership
$z_{ik}z_{jk}$, \textsc{AICoG}'s distance $e^{-d_A}$, shared membership
times the full distance, and \textsc{Ace}
(Appendix~\ref{app:ablation}).
The three mechanisms containing a distance term differ by at most $0.009$ AUC
on real graphs, while shared membership alone is $0.02$--$0.07$ lower
(Table~\ref{tab:ablation}). On \textsl{GrQc} and \textsl{HepTh}, the
difference between \textsc{Ace} and \textsc{AICoG} narrows when the prior
is removed (Table~\ref{tab:ablation-prior}), indicating that their predictive
performance is largely determined by estimation rather than the channel rule. The latent representations differ more substantially. On graphs generated by
the \textsc{Ace} likelihood, the error of a distance-only fit drops from
$0.78$ to $0.47$ after orthogonal alignment, while \textsc{Ace} changes only
from $0.47$ to $0.45$ (Table~\ref{tab:ablation-synth}). This effect depends on the generating mechanism.
When ACE is fitted to graphs generated from shared
membership times full distance, its membership error
also decreases substantially after orthogonal
alignment (0.73 to 0.34). On real graphs, the complement term
reallocates a median of $1$--$6\%$ of the edge composition relative to the
Hadamard closure and changes the dominant channel on $5$--$11\%$ of held-out
edges (Table~\ref{tab:explanation-stats}).

% ------------------------------------------------------------------
% Compact figure block: Figures 2--4 share one float.
% ------------------------------------------------------------------

\textbf{Sparse and semantically structured explanations.}
We show that ACE provides concise, actionable
edge explanations: a few channels dominate each prediction,
their removal yields exact counterfactuals, and the learned
channels exhibit semantic structure without label supervision. For held-out edges from the best $K=9$ fit, using the precision--recall
break-even threshold $\tau$, \textsc{Ace} uses on average $1.7$--$2.2$
effective channels per edge. The median dominant allocation is $0.82$--$0.92$,
compared with $0.64$--$0.66$ for degree-matched null pairs
(Table~\ref{tab:explanation-stats}).
This concentration also yields short counterfactual explanations, with the
minimal removal set given exactly by~\eqref{eq:minimal-removal}
(Figure~\ref{fig:explanations}a--b).
Removing a single channel halves the probability of $85$--$95\%$ of held-out
edges, while higher-confidence predictions require more channels to be
removed. At $p/\tau=500$, about five of nine channels are needed. The learned channels also exhibit semantic structure.
On \textsl{Cora}, fitted without topic labels, the links lost after removing
a channel are concentrated in a single topic, which accounts for
$30$--$92\%$ of their endpoints compared with $2$--$23\%$ among the
remaining links (Figure~\ref{fig:explanations}c,
Table~\ref{tab:lost-links-labelled}).
Across $K=9$, $17$, and $33$, each channel is dominated by one within-topic
pair at a median $3.5$--$3.7$ times its base rate
(Table~\ref{tab:cora-channel-topics}). The same semantic enrichment extends to \textsl{Citeseer}
and \textsl{LastFM}, with median majority-class shares
of $55\%$, $64\%$, and $70\%$ among channel-removed
links on \textsl{Cora}, \textsl{Citeseer}, and
\textsl{LastFM}, respectively, compared with
$13\%$, $18\%$, and $10\%$ among surviving links
($K=17$; Appendix~K, Table \ref{tab:lost-links-labelled} and Figure \ref{fig:lost-links-labelled}).

\begin{figure}[t]
    \centering
    \captionsetup{font=footnotesize,skip=2pt}
    \captionsetup[subfigure]{font=scriptsize,skip=1pt}

    \begin{subfigure}[t]{0.235\textwidth}
        \centering
        \includegraphics[width=0.9\linewidth]{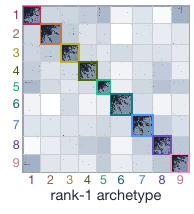}
        \caption{$r=1$ (dominant)}
    \end{subfigure}
    \hfill
    \begin{subfigure}[t]{0.235\textwidth}
        \centering
        \includegraphics[width=0.9\linewidth]{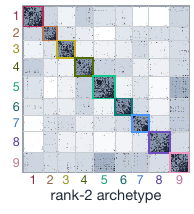}
        \caption{$r=2$ (second-largest)}
    \end{subfigure}
    \hfill
    \begin{subfigure}[t]{0.235\textwidth}
        \centering
        \includegraphics[width=0.9\linewidth]{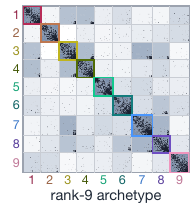}
        \caption{$r=K=9$ (smallest)}
    \end{subfigure}
    \hfill
    \begin{subfigure}[t]{0.245\textwidth}
        \centering
        \includegraphics[width=\linewidth]{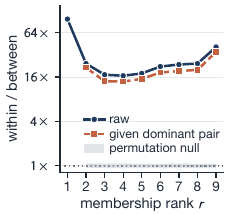}
        \caption{Connectivity across ranks}
    \end{subfigure}
    \caption{
\textbf{GrQc Relational structure and membership ranks.}
\textsc{Ace} with $K=9$.
(a--c) Adjacency reordered by the archetype occupying rank $r$,
nodes grouped by archetype, sorted by membership magnitude. Each block pair is shaded by
its edge density (log scale).
(d) Within- versus between-archetype connectivity across ranks.
The conditioned curve controls for the dominant-archetype pair, and the shaded
band is the 95\% null interval via dominant-archetype group permutations. Lower-rank enrichment persists after this control.
}
    \label{fig:rank_structure}
\end{figure}

\textbf{Relational structure across membership ranks.} We show that ACE's lower-ranked memberships
capture relational structure beyond the dominant partition,
demonstrating the additional connectivity information retained
by continuous compositions rather than hard assignments. We fit \textsc{Ace} with $K=9$ on \textsl{GrQc} and let
$k_i^{(r)}$ denote the archetype occupying the $r$-th largest
component of $\mathbf z_i$.
Figure~\ref{fig:rank_structure}(a--c) reorders the adjacency by
$k_i^{(r)}$ for the dominant ($r=1$), second-largest ($r=2$),
and smallest ($r=K$) memberships.
Clear structure remains beyond the dominant partition.
We quantify connectivity enrichment at each rank by
$\eta_r =
P(A_{ij}=1\mid k_i^{(r)}=k_j^{(r)})
\big/
P(A_{ij}=1\mid k_i^{(r)}\neq k_j^{(r)})$.
To account for associations with dominant membership, we also compute
an adjusted enrichment $\eta_r^{\mathrm{adj}}$ by stratifying pairs
according to their unordered dominant-archetype pair
$\{k_i^{(1)},k_j^{(1)}\}$ and using a Mantel--Haenszel adjusted
risk ratio \citep{Greenland1985EstimationOA}.
For the lower ranks, we construct a permutation null by shuffling
rank-$r$ labels within dominant-archetype groups, preserving their
conditional distribution while removing residual associations
with connectivity.
Figure~\ref{fig:rank_structure}d shows enrichment across all ranks.
Adjustment produces a modest reduction, and lower-rank
enrichment remains above the null.
Thus, the learned compositions retain relational structure not
explained solely by dominant membership.

\textbf{Counterfactuals against refitting \& Membership interventions.} We examine whether ACE's channel explanations
remain informative after model refitting and how membership
interventions affect its edge explanations and predictions.
For each channel on \textsl{Cora}, \textsl{GrQc}, and
\textsl{HepTh}, we remove its attributed training edges,
refit \textsc{Ace} three times from scratch, and compare
with removing the same number of random training edges.
Held-out edges attributed to the removed channel lose
a median $4.5$--$6.9$ in log-probability, compared with
$0.02$--$0.06$ for other held-out edges and about $0.5$
under random removal.
The closed-form removal effect identifies which held-out
edges are most affected by refitting
(Figure~\ref{fig:refit}a), although it underestimates
the magnitude of the change ($2.0$--$2.1$ versus
$4.5$--$6.9$). We also examine membership interventions on
\textsl{Cora}, using models fitted without topic labels. We increase one archetype membership for 300 nodes,
using a disjoint half of the nodes to map archetypes
to topics.
Across all 2{,}201 interventions, the targeted archetype's
allocation on existing links increases within the bounds
of~\eqref{eq:membership-response}.
Equation~\ref{eq:membership-target} also brackets the
required perturbation for all 3{,}406 evaluated edges
(Figure~\ref{fig:interventions}d,
Table~\ref{tab:interventions}). Beyond these theoretical guarantees,
the interventions also redirect predicted links towards
the targeted topic.
For topic-pure archetypes, its share rises from
$8.9\%$ to $49.2\%$ among the node's 20 most
probable new links, compared with an $18.4\%$ base rate,
while the node's original topic falls from $61\%$
to $29\%$ (Figure~\ref{fig:interventions}e).

% Add to the preamble if not already loaded:
% \usepackage{wrapfig}
% \usepackage{caption}
% \usepackage{xcolor}
% \usepackage{booktabs}
% \usepackage{graphicx}

\begingroup
\setlength{\intextsep}{5pt}
\setlength{\columnsep}{12pt}

\begin{wrapfigure}{r}{0.56\textwidth}
\vspace{-8pt}
\centering

\begin{minipage}[t]{\linewidth}
\vspace{0pt}
\centering
\captionsetup{font=footnotesize,skip=3pt}
\captionof{table}{Refitting faithfulness ($K=9$).}
\label{tab:refit-main}

\begingroup
\scriptsize
\setlength{\tabcolsep}{2.5pt}
\renewcommand{\arraystretch}{0.94}

\resizebox{1\linewidth}{!}{%
\begin{tabular}{@{}lccc@{}}
\toprule
 & Cora & GrQc & HepTh \\
\midrule
ACE: hit AUROC
 & \textbf{.864} & \textbf{.956} & \textbf{.946} \\
DC-MMSBM: hit AUROC
 & .469 & .775 & .526 \\
\midrule
ACE: hits attributed to $k$
 & .736 & .841 & .812 \\
DC-MMSBM: hits attributed to $k$
 & .319 & .529 & .287 \\
\midrule
ACE: attributed $\Delta\log p$
 & $-4.51$ & $-6.92$ & $-5.53$ \\
ACE: random-removal $\Delta\log p$
 & $-.532$ & $-.452$ & $-.530$ \\
\bottomrule
\end{tabular}%
}
\endgroup
\end{minipage}

\begin{minipage}[t]{\linewidth}
\vspace{5pt}
\centering
\captionsetup{font=footnotesize,skip=3pt}
\captionof{table}{Membership interventions on Cora.}
\label{tab:interventions-main}

\begingroup
\scriptsize
\setlength{\tabcolsep}{2.5pt}
\renewcommand{\arraystretch}{0.94}

\resizebox{0.8\linewidth}{!}{%
\begin{tabular}{@{}lccc@{}}
\toprule
Model &
\shortstack{Target-led\\links} &
\shortstack{Target\\allocation} &
\shortstack{Target\\topic} \\
\midrule
ACE
 & \textbf{91.0\%} & \textbf{81.9\%} & 56.4\% \\
DC-MMSBM
 & 2.6\% & 2.7\% & \textbf{81.3\%} \\
AICoG
 & -- & -- & 34.1\% \\
\bottomrule
\end{tabular}%
}
\endgroup
\end{minipage}

\includegraphics[width=\linewidth]
{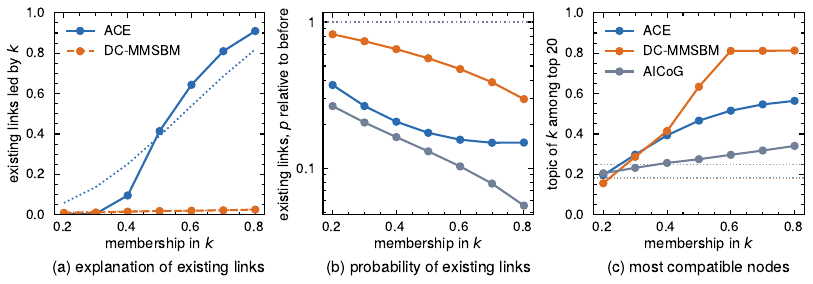}

\vspace{-5pt}
\captionsetup{font=footnotesize,skip=3pt}
\caption{Membership interventions on Cora.
(a) Target-channel dominance on existing links;
(b) relative link probability;
(c) target-topic share among predicted links.}
\label{fig:edge-intervention-main}
\vspace{-0pt}
\end{wrapfigure}

\noindent\textbf{Edge-attribution faithfulness under refitting.}
The refitting experiment also allows a direct comparison
of whether ACE's channel explanations or DC-MMSBM's
role attributions better anticipate changes in held-out
predictions. Each model's original removal scores are
evaluated against the $10\%$ of held-out edges most
affected by its own refitting
(Table~\ref{tab:refit-main}; Appendix~M).
ACE achieves AUROC $0.864/0.956/0.946$ on
\textsl{Cora}/\textsl{GrQc}/\textsl{HepTh}, substantially
exceeding DC-MMSBM's $0.469/0.775/0.526$.
Moreover, $73.6$--$84.1\%$ of the most affected
edges are attributed to the removed ACE channel,
versus $28.7$--$52.9\%$ for DC-MMSBM.
Thus, ACE's edge explanations are substantially more
consistent with prediction sensitivity after refitting
than DC-MMSBM's role attributions under this protocol.
This agreement is not guaranteed by
Theorem~\ref{thm:removal}, which concerns channel
removal with fixed parameters.

\textbf{Membership interventions and explanatory control.}
We further compare how changes in node membership affect
the explanations of existing links under ACE and DC-MMSBM.
For topic-pure archetypes on \textsl{Cora}, at matched
target membership $z_{ik}=0.8$, the targeted archetype
becomes the dominant explanation for $91.0\%$ of
existing links under \textsc{Ace}, compared with
$2.6\%$ under DC-MMSBM; the corresponding mean
allocations are $81.9\%$ and $2.7\%$
(Table~\ref{tab:interventions-main},
Figure~\ref{fig:edge-intervention-main}).
Conversely, DC-MMSBM achieves stronger semantic
redirection of predicted links ($81.3\%$ versus
$56.4\%$ for \textsc{Ace}).
This shows that directing predictions towards a
semantic group does not necessarily make the
corresponding role dominant in the explanations
of existing edges. ACE instead couples archetype
membership directly to edge-level allocation,
with the monotonic response and quantitative
bounds established by
Theorem~\ref{thm:membership-response}.

\par
\endgroup

%% file: conclusion.tex
%\section{Conclusion \& Limitations}
%We introduced \textsc{Ace}, a compositional graph model in which the same archetype-specific channels used to predict an edge also provide its explanation. Each channel combines shared participation in one archetype with Aitchison agreement over the complementary composition, yielding an edge-level allocation that supports exact channel removal and predictable membership interventions. Empirically, \textsc{Ace} remains competitive in link prediction while recovering stable archetypes, producing sparse and semantically structured edge explanations, identifying the training evidence on which predictions depend after refitting, and revealing relational structure beyond dominant membership. Together, these results show how compositional geometry can move self-explainability from node representations to the interactions themselves. We focused on the transductive setting, although \textsc{Ace} can be extended to unseen nodes by replacing the free node parameters with a GNN encoder. The learned archetypes are identifiable up to permutation, but their substantive interpretation still requires external information. Channel removal should also be understood as a counterfactual intervention on the fitted model rather than a causal intervention on the observed graph.

\section{Conclusion \& Limitations}

%We introduced \textsc{Ace}, a compositional graph model whose archetype-specific channels determine both edge predictions and their explanations. Combining shared membership with complementary Aitchison agreement, the resulting edge allocation supports exact channel removal and bounded responses to membership interventions. \textsc{Ace} remains competitive in link prediction while recovering stable archetypes and producing sparse, semantically structured explanations. Channel removal also identifies predictions most affected by removing attributed training edges and refitting. Our experiments are transductive, although an encoder can extend the model to unseen nodes. Channel removal is a counterfactual of the fitted model rather than a causal intervention on the observed graph.

We introduced \textsc{Ace}, a compositional graph model whose
archetype-specific channels determine both edge predictions and their
explanations. Combining shared membership with complementary Aitchison
agreement, the resulting edge allocation supports exact fixed-model channel removal
and bounded responses to membership interventions. Unlike a global-distance mechanism, ACE's coordinate-specific
channels break continuous rotational symmetry, while retaining
competitive predictive performance. \textsc{Ace} remains competitive in link prediction while exhibiting greater archetype-orientation stability
on channel-generated graphs
and producing sparse, semantically structured explanations. Original channel attributions also identify held-out predictions
most affected by removing attributed training edges and refitting,
with stronger attribution--refitting consistency than DC-MMSBM
under the evaluated protocol. Our experiments are transductive, although an encoder could extend the model to unseen nodes. Channel removal is a counterfactual of the
fitted model rather than a causal intervention on the observed graph.

%% file: statements.tex
\section*{AI Use Statement}
In this work, we used generative AI tools for feedback on the experimental methodology, for assistance with writing code, for drafting proof sketches, and for drafting and editing parts of the paper. We did not use them to formulate the mathematical claims, to develop the conceptual framework or to interpret the results. 

We have reviewed all AI-assisted work. All code has been verified by the authors. Furthermore, every proof was derived and checked in full by the authors. Lastly, all experimental design decisions and all interpretation of the results are the authors'. We take full responsibility for the final content of this work, including text, claims and artifacts produced with the aid of generative AI.

\section*{Ethics Statement}
The authors have read the ICLR Code of Ethics and adhere to it. All used datasets are standard in the graph representation learning literature and publicly available. No new data were collected and no human subjects were involved.

\section*{Reproducibility Statement}
The code for the model and its training is included as supplementary material and all datasets used are publicly available. Furthermore, the training setup, hyperparameters, splits and model-selection rule are reported in Appendix~\ref{app:experimental_details}, and the protocol of each experiment in the appendix section that reports it.

%% file: appendix.tex
\section{Experimental Details}
\label{app:experimental_details}
\begin{table}[htbp]
 \centering
 \caption{Dataset statistics. $N$: nodes; $|E|$: edges; $C$: classes (``--'': unlabelled).}
 \label{tab:datasets}
 \begin{tabular}{lccccccc}
 \toprule
  & \textit{LastFM} & \textit{Citeseer} & \textit{Cora} & \textit{DBLP} & \textit{AstroPh} & \textit{GrQc} & \textit{HepTh} \\
 \midrule
 $N$   & 7,624  & 3,327 & 2,708 & 27,199 & 17,903  & 5,242  & 8,638  \\
 $|E|$ & 55,612 & 9,104 & 5,278 & 66,832 & 197,031 & 14,496 & 24,827 \\
 $C$   & 18     & 6     & 7     & --     & --      & --     & --     \\
\bottomrule
\end{tabular}
\end{table}
For link prediction we hold out half of the edges, drawn uniformly among the edges outside a random spanning tree such that the training graph stays connected, and sample an equivalent amount of non-edges uniformly. All methods share the same splits. For the labelled-graph explanation analyses the models are fitted on the full graph without using the labels.

\paragraph{ACE.}
Node coordinates and activities are optimised jointly with Adam at learning rate $0.01$ for 5,000 epochs, with the rate quartered after 4,000. During the first 500 epochs only the activity scale is fitted. Each update uses all training edges and five times as many non-edges, drawn uniformly with replacement, with the factor $U/B$ of~\eqref{eq:training-loss} making the sampled term unbiased. Sampled pairs that are training edges are discarded from the non-edge term, except for \textsc{AICoG}, which samples uniformly over all pairs. Held-out pairs are never excluded for any model. Thus as in \citet{nakis2026aicog}, an edge removed by the split may be sampled as a non-edge, so the model treats the held-out half of the graph as unobserved zeros rather than conditioning on it. In all experiments $s_g=s_\gamma$, $\mu_\beta=2\mu_\gamma$ and $w_\beta/s_\beta^2 = N/(4s_\gamma^2)$, such that the Gaussian penalty of~\eqref{eq:prior} reduces to $\|\mathbf C\|_F^2/(2s_c^2)+\|\boldsymbol\gamma-\mu_\gamma\mathbf1_N\|_2^2/(2s_\gamma^2)$, with $s_c=2$ on the compositional coordinates and $s_\gamma=3$ on the activities around $\mu_\gamma=-3$. These are fixed for every graph and every $K$, and the mechanism ablation of Appendix~\ref{app:ablation} removes the prior by setting both scales to 100. Coordinates are initialised from a spectral embedding of the training adjacency, except where random initialisation is stated. The complement distance is evaluated as $\sqrt{\max\{D_{ij,k}^2, \varepsilon\}}$ with $\varepsilon=10^{-12}$. The training objective reported for model selection is the mean loss over the last 200 epochs.

\paragraph{Hardware.}
All fits run on a single NVIDIA RTX A5000. One fit of 5,000 epochs takes about one minute on GrQc at any $K$, and between 1 and 4 minutes on AstroPh, the largest graph, going from $K=9$ to $K=65$.

\section{Node Classification}
\label{app:node_classification}
\input{tables/classification}
Given that classification is not part of the explainability claim, we only report it as evidence for the representation's usefulness. We compare ACE with AICoG, the strongest compositional model in Table~\ref{tab:lp}, and with the MMSBM, the mixed-membership baseline fitted under our training pipeline. Each model is fitted on the full labelled graph without using the labels, and its memberships in centred log-ratio coordinates are fixed features for a multinomial logistic regression and for k-nearest neighbours on the same 40/10/50 stratified split (Table~\ref{tab:classification}). Under kNN the distance is the Aitchison distance between the fitted compositions.

Under logistic regression AICoG performs better than ACE by 0.005--0.046 micro-F1, and both are above the MMSBM. Under kNN, AICoG and ACE are within 0.009 in every cell. Thus, the two representations carry comparable class information, and the gap under the linear classifier reflects how the class information is organised in the representation rather than its absence. The MMSBM demonstrates the opposite pattern. It improves sharply with $D$ under logistic regression from 0.39 to 0.78 on Cora, but remains at 0.30--0.46 under kNN. Furthermore, the validation selects $k=3$ for MMSBM, while selecting 20 and 50 for ACE and AICoG, respectively. The MMSBM's near-hard memberships place nodes in a few corners of the simplex, and consequently the neighbourhood says little about a node even when a linear boundary can separate the corners. This near-hard structure is also consistent with the instability observed for the degree-corrected variant under refitting (Appendix~\ref{app:refit}).

\section{Complement Geometry}
\label{app:geometry}

\paragraph{CLR and ILR coordinates.}
Recall that $K$ counts composition parts and $D=K-1$ is the intrinsic
latent dimension. Let $\mathbf V\in\mathbb R^{K\times D}$ have
orthonormal columns spanning $H_K$, so
$\mathbf V^\top\mathbf V=\mathbf I_D$ and
$\mathbf V^\top\mathbf1_K=\mathbf0_D$; $\mathbf I_r$ denotes the
$r\times r$ identity matrix. The ILR vector
$\mathbf u_i=\mathbf V^\top\mathbf c_i\in\mathbb R^D$
satisfies $\mathbf c_i=\mathbf V\mathbf u_i$ and
$\|\mathbf u_i-\mathbf u_j\|_2=\|\mathbf c_i-\mathbf c_j\|_2$.
Thus CLR and ILR represent the same Euclidean geometry.
Stacking ILR vectors as rows gives the matrix representation
\begin{equation}
\mathbf U=[\mathbf u_1\ \cdots\ \mathbf u_N]^\top\in\mathbb R^{N\times D},
\qquad
\mathbf U=\mathbf C\mathbf V,
\quad
\mathbf C=\mathbf U\mathbf V^\top.
\label{eq:ilr-matrices}
\end{equation}
Each row of $\mathbf U$ contains $D$ unconstrained coordinates, whereas
the corresponding row of $\mathbf C$ contains $K=D+1$ coordinates with
sum zero. A baseline with latent dimension $D$ therefore matches the
number of independent compositional coordinates when $K=D+1$.

\paragraph{Complement identity.}
Fix a pair $(i,j)$ and write $\mathbf b=\mathbf c_i-\mathbf c_j$,
$b_k=b_{ij,k}$, and $D_k=D_{ij,k}$. Because
$\sum_{\ell=1}^K b_\ell=0$, the CLR difference between the complementary
subcompositions has entries $b_\ell+b_k/(K-1)$ for $\ell\ne k$.
Closure changes all log entries by the same constant, which cancels on
centring. Expanding the squared norm gives
\begin{equation}
D_k^2
=\sum_{\ell\ne k}\left(b_\ell+\frac{b_k}{K-1}\right)^2
=\|\mathbf b\|_2^2-\frac{K}{K-1}b_k^2.
\label{eq:complement-proof}
\end{equation}
This proves the complement identity. The sum of squares is
nonnegative and vanishes exactly when the two complementary
subcompositions agree. The restriction $K\geq3$ ensures that each
complement has at least two parts; a one-part complement has zero
Aitchison distance.

\paragraph{Ordering and retained information.}
For a fixed pair,~\eqref{eq:complement-proof} gives
\begin{equation}
\mathop{\rm arg\,max}_{k\in[K]}D_k
=\mathop{\rm arg\,min}_{k\in[K]}|b_k|,
\qquad
\mathop{\rm arg\,min}_{k\in[K]}D_k
=\mathop{\rm arg\,max}_{k\in[K]}|b_k|.
\label{eq:complement-order}
\end{equation}
These equalities include all tied indices.
Here $|b_k|$ is the difference in centred log membership, so the
ordering must be read relative to the endpoints' geometric means.
Summing the squared distances and rearranging also gives
\begin{equation}
\sum_{k=1}^K D_k^2=\frac{K(K-2)}{K-1}\|\mathbf b\|_2^2,
\qquad
b_k^2=\frac{K-1}{K}\left(\|\mathbf b\|_2^2-D_k^2\right).
\label{eq:complement-recovery}
\end{equation}
Consequently, the vector of complement distances determines the
magnitude of every CLR difference coordinate, as well as the full
distance. Its sum alone retains only the full squared distance.
Signs are lost: $\mathbf b$ and $-\mathbf b$ always give the same
complement distances.

\paragraph{Shared and differential coordinates.}
Let $\mathbf a=(\mathbf c_i+\mathbf c_j)/2$ and
$\mathbf D=(D_1,\ldots,D_K)^\top\in\mathbb R_{\geq0}^K$;
this bold vector collects complement distances, while the scalar $D=K-1$
denotes latent dimension. The pair $(\mathbf a,\mathbf b)$
determines both endpoints:
$\mathbf c_i=\mathbf a+\mathbf b/2$ and
$\mathbf c_j=\mathbf a-\mathbf b/2$.
The Aitchison midpoint
$\mathbf m_{ij}=\mathcal C((\sqrt{z_{ik}z_{jk}})_{k=1}^K)$
satisfies $\operatorname{clr}(\mathbf m_{ij})=\mathbf a$.
The shared-membership allocation and channel posterior are
\begin{equation}
\mathbf q_{ij}=\operatorname{softmax}(2\mathbf a),
\qquad
\boldsymbol\omega_{ij}=\operatorname{softmax}(2\mathbf a-\mathbf D).
\label{eq:shared-differential}
\end{equation}
The vectors $\mathbf a$ and $\mathbf b$ can be chosen independently in
$H_K$: each choice gives valid endpoints by softmax. Hence there is no
forced opposition between the ranking of shared membership and that of
complement compatibility. The two rankings can reinforce or oppose one
another. The complement-distance ordering in
~\eqref{eq:complement-order} concerns $\mathbf b$.

For the absolute prediction, define
$\operatorname{LSE}(\mathbf v)=\log\sum_k e^{v_k}$.
Substitution into the channel sum gives
\begin{equation}
\log\frac{p_{ij}}{1-p_{ij}}
=\gamma_i+\gamma_j+\operatorname{LSE}(2\mathbf a-\mathbf D)
-\operatorname{LSE}(\mathbf a+\mathbf b/2)
-\operatorname{LSE}(\mathbf a-\mathbf b/2).
\label{eq:complete-readout}
\end{equation}
The endpoint normalisers cancel from the posterior and remain in
the absolute edge odds. Exchanging the endpoints replaces $\mathbf b$
by $-\mathbf b$ and preserves $\mathbf a$, $\mathbf D$,
$\boldsymbol\lambda_{ij}$, $p_{ij}$, and $\boldsymbol\omega_{ij}$.

\section{Proof of the Representation Result}
\label{app:separation}

\begin{proof}[Proof of Theorem~\ref{thm:separation}]
Let $\mathbf e_k\in\mathbb R^K$ denote the $k$th standard basis vector.
Fix $t>0$ and define
$$
\mathbf b=t(\mathbf e_1-\mathbf e_2),
\qquad
\widetilde{\mathbf b}=t(\mathbf e_1-\mathbf e_3).
$$
Construct two pairs of compositions by $
\mathbf x=\operatorname{softmax}(\mathbf b/2),
\ 
\mathbf y=\operatorname{softmax}(-\mathbf b/2),
$
and
$
\widetilde{\mathbf x}
=\operatorname{softmax}(\widetilde{\mathbf b}/2),
\ 
\widetilde{\mathbf y}
=\operatorname{softmax}(-\widetilde{\mathbf b}/2).
$

All four softmax normalising constants are
$
a=e^{t/2}+e^{-t/2}+K-2.
$
Hence, for every $k\in[K]$,
$
x_k y_k
=
\widetilde{x}_k\widetilde{y}_k
=
a^{-2},
$
and therefore
$$
\mathbf x\circ\mathbf y
=
\widetilde{\mathbf x}\circ\widetilde{\mathbf y}.
$$
For the Aitchison distance, notice that
$$
d_A(\mathbf x,\mathbf y)
=\|\mathbf b\|_2
=\sqrt{2}\,t
=\|\widetilde{\mathbf b}\|_2
=d_A(\widetilde{\mathbf x},\widetilde{\mathbf y}).
$$
Thus the two pairs have the same Hadamard product and the same 
Aitchison distance. At the same time, for the first pair,
$$
D_1(\mathbf x,\mathbf y)
=
D_2(\mathbf x,\mathbf y)
=
t\sqrt{\frac{K-2}{K-1}},
$$
and
$
D_k(\mathbf x,\mathbf y)=\sqrt{2}\,t,
\  k\geq3.
$ For the second pair,
$$
D_1(\widetilde{\mathbf x},\widetilde{\mathbf y})
=
D_3(\widetilde{\mathbf x},\widetilde{\mathbf y})
=
t\sqrt{\frac{K-2}{K-1}},
$$
and $
D_k(\widetilde{\mathbf x},\widetilde{\mathbf y})
=\sqrt{2}\,t,
\  k\notin\{1,3\}.$

Next, by~\eqref{eq:channels} and~\eqref{eq:allocation}, for arbitrary compositions $\mathbf u,\mathbf v\in\mathcal S^{K-1}$,
$$
\omega_k(\mathbf u,\mathbf v)
=
\frac{u_kv_k e^{-D_k(\mathbf u,\mathbf v)}}
{\sum_{\ell=1}^K u_\ell v_\ell e^{-D_\ell(\mathbf u,\mathbf v)}}.
$$
In our construction, $x_k y_k=\widetilde{x}_k\widetilde{y}_k=a^{-2}$ for every $k$, so the common factor $a^{-2}$ cancels from numerator and denominator. Moreover, if we denote
$$
d_-=t\sqrt{\frac{K-2}{K-1}}, \qquad \text{and} \qquad
d_+=\sqrt{2}\,t.
$$
Then, both allocations, $\boldsymbol\omega (x,y)$ and $\boldsymbol\omega (\widetilde{\mathbf x},\widetilde{\mathbf y})$, have the same denominator, $$
Z=2e^{-d_-}+(K-2)e^{-d_+}.
$$ Therefore,
$$
\omega_2(\mathbf x,\mathbf y)=\frac{e^{-d_-}}{Z},
\qquad
\omega_3(\mathbf x,\mathbf y)=\frac{e^{-d_+}}{Z},
$$
whereas
$$
\omega_2(\widetilde{\mathbf x},\widetilde{\mathbf y})
=\frac{e^{-d_+}}{Z},
\qquad
\omega_3(\widetilde{\mathbf x},\widetilde{\mathbf y})
=\frac{e^{-d_-}}{Z}.
$$
Since $K\geq3$ and $t>0$, it follows that $d_-<d_+$. Thus,
$$
\omega_2(\mathbf x,\mathbf y)>\omega_3(\mathbf x,\mathbf y),
\qquad
\omega_2(\widetilde{\mathbf x},\widetilde{\mathbf y})
<
\omega_3(\widetilde{\mathbf x},\widetilde{\mathbf y}),
$$
and therefore $
\boldsymbol\omega(\mathbf x,\mathbf y)
\neq
\boldsymbol\omega(\widetilde{\mathbf x},\widetilde{\mathbf y}),
$ completing the proof.

\end{proof}

The archetype labels are held fixed in this comparison.
The constructed pairs have equal total odds when their summed
activities agree. The result concerns the information in the channel
allocation; predictive gains require empirical evidence.

\section{Separation from Finite Bilinear Decoders}
\label{app:bilinear}

We examine whether the interaction defined by the channels can be
represented exactly by a bilinear decoder after transforming the node
compositions. The channel sum and the corresponding edge probability
when the pairwise activity term satisfies $\gamma_i+\gamma_j=0$ are
\begin{equation}
F(\mathbf x,\mathbf y)=\sum_{k=1}^{K}M_k(\mathbf x,\mathbf y),
\qquad
p_0(\mathbf x,\mathbf y)=\frac{F(\mathbf x,\mathbf y)}
{1+F(\mathbf x,\mathbf y)}.
\label{eq:structural-decoder}
\end{equation}
Here $F$ is the total edge odds with zero summed activity,
$\log F$ is the corresponding log-odds, and $p_0$ is the edge
probability. Considering all three quantities distinguishes the
interaction function from the choice of probability scale.

\begin{theorem}[No exact finite-dimensional bilinear representation]
\label{thm:finite-bilinear}
For fixed $K\geq3$ and each $G\in\{F,\log F,p_0\}$, there are no finite
integer $d\geq1$, maps
$\boldsymbol\phi,\boldsymbol\psi:\mathcal S^{K-1}\to\mathbb R^d$,
matrix $\mathbf B\in\mathbb R^{d\times d}$, and functions
$a,b:\mathcal S^{K-1}\to\mathbb R$ such that
\begin{equation}
G(\mathbf x,\mathbf y)
=
\boldsymbol\phi(\mathbf x)^\top\mathbf B\boldsymbol\psi(\mathbf y)
+a(\mathbf x)+b(\mathbf y)
\label{eq:finite-bilinear}
\end{equation}
for every $\mathbf x,\mathbf y\in\mathcal S^{K-1}$.

\end{theorem}
Importantly, the maps $\phi, \psi$ and the additive terms $a,b$ may be nonlinear.

The hypothetical decoder dimension $d$ is unrestricted and may differ
from the model's latent dimension $D=K-1$.
Thus, fixing the number of explanation channels does not impose a
finite-dimensional bilinear interaction. The result also covers
bilinear log-odds with node activities, since these contribute
additive node-specific terms. The comparison concerns exact equality over the simplex.

\begin{proof}[Proof of Theorem~\ref{thm:finite-bilinear}]
For \(t\in\mathbb R\), define
$
 v(t)=t(\mathbf e_1-\mathbf e_2)
$
and consider the one-parameter family
$
\mathbf r(t)
=
\operatorname{softmax}( v(t)).
$
We first compute its CLR coordinates explicitly. Let
$
Z(t)=\sum_{\ell=1}^K e^{v_\ell(t)}.
$
Then
$$
r_k(t)=\frac{e^{v_k(t)}}{Z(t)},
$$
and therefore
$
\log r_k(t)=v_k(t)-\log Z(t).
$
Since
$
\sum_{k=1}^K v_k(t)
=
0,
$
we have
$$
\frac{1}{K}\sum_{\ell=1}^K \log r_\ell(t)
=
\frac{1}{K}\sum_{\ell=1}^K v_\ell(t)-\log Z(t)
=
-\log Z(t).
$$
Hence, for every \(k\in[K]\),
$$
\operatorname{clr}(\mathbf r(t))_k
=
\log r_k(t)
-
\frac{1}{K}\sum_{\ell=1}^K\log r_\ell(t)
=
v_k(t).
$$
Thus,
\(
\operatorname{clr}(\mathbf r(t))=
t(\mathbf e_1-\mathbf e_2).
\) It follows that, for \(s,t\in\mathbb R\),
$$
\mathbf b
:=
\operatorname{clr}(\mathbf r(s))
-
\operatorname{clr}(\mathbf r(t))
=
(s-t)(\mathbf e_1-\mathbf e_2).
$$
Consequently,
$
\|\mathbf b\|_2^2=2(s-t)^2,
$
while
$
b_1=s-t,
\
b_2=-(s-t),
\
b_k=0\quad (k\geq3).
$
Using 
$$
D_k(\mathbf r(s),\mathbf r(t))^2
=
\|\mathbf b\|_2^2
-
\frac{K}{K-1}b_k^2.
$$
Therefore,
$$
D_1(\mathbf r(s),\mathbf r(t))^2
=
D_2(\mathbf r(s),\mathbf r(t))^2
=
\left(
2-\frac{K}{K-1}
\right)(s-t)^2
=
\frac{K-2}{K-1}(s-t)^2,
$$
whereas, for \(k\geq3\),
$ \ 
D_k(\mathbf r(s),\mathbf r(t))^2
=
2(s-t)^2.
$ Thus,
\begin{equation}
D_k(\mathbf r(s),\mathbf r(t))
=
\rho_k|s-t|,
\qquad
\rho_1=\rho_2=\sqrt{\frac{K-2}{K-1}},
\qquad
\rho_k=\sqrt{2},\quad k\geq3.
\label{eq:bilinear-slice}
\end{equation}
Since \(K\geq3\), every \(\rho_k\) is strictly positive. Fix \(s\in\mathbb R\), and define
\begin{equation}
h_s(t)=
 F(\mathbf r(s),\mathbf r(t))=
\sum_{k=1}^K
r_k(s)r_k(t)e^{-\rho_k|s-t|}.
\label{eq:bilinear-section}
\end{equation}
Each \(r_k(t)\) is smooth on \(\mathbb R\), and
\(e^{-\rho_k|s-t|}\) is smooth on
\((-\infty,s)\) and \((s,\infty)\). Hence \(h_s\) is smooth away
from \(t=s\). For each \(k\in[K]\), set
$$
H_{k,s}(t)
=
r_k(s)r_k(t)e^{-\rho_k|s-t|},
$$
so that
$
h_s(t)=\sum_{k=1}^K H_{k,s}(t).
$
For \(t>s\),
$$
H_{k,s}'(t)
=
r_k(s)e^{-\rho_k(t-s)}
\left(
r_k'(t)-\rho_k r_k(t)
\right).
$$
Taking \(t\downarrow s\) gives
\begin{equation}
H_{k,s}'(s^+)
= r_k(s)r_k'(s)
-\rho_k r_k(s)^2.
\label{eq:right-derivative-channel}
\end{equation}
Similarly, for \(t<s\),
$$
H_{k,s}'(t)
=
r_k(s)e^{-\rho_k(s-t)}
\left(
r_k'(t)+\rho_k r_k(t)
\right).
$$
Taking \(t\uparrow s\) gives
\begin{equation}
H_{k,s}'(s^-)
=
r_k(s)r_k'(s)
+
\rho_k r_k(s)^2.
\label{eq:left-derivative-channel}
\end{equation}
Subtracting \eqref{eq:left-derivative-channel} from
\eqref{eq:right-derivative-channel},
$$
H_{k,s}'(s^+)-H_{k,s}'(s^-)
=
-2\rho_k r_k(s)^2.
$$
Since the sum in \eqref{eq:bilinear-section} is finite,
\begin{equation}
h_s'(s^+)-h_s'(s^-)
=
-2\sum_{k=1}^K \rho_k r_k(s)^2
<0.
\label{eq:bilinear-jump}
\end{equation}
The strict inequality follows because
\(\rho_k>0\) and \(r_k(s)>0\) for every \(k\).
Now let
$$
g(u)\in
\left\{
u,\log u,\frac{u}{1+u}
\right\}.
$$
These choices correspond respectively to
$
G=F,
\
G=\log F,
\
G=p_0.
$
Since every summand in \eqref{eq:bilinear-section} is positive,
$
h_s(t)>0
\
\text{for every }s,t\in\mathbb R.
$
Moreover,
$
g'(u)>0
\
\text{for every }u>0
$
for each of the three choices of \(g\).

The function \(h_s\) is continuous at \(t=s\), and its two
one-sided derivatives exist. Applying the one-sided chain rule gives

$$
(g\circ h_s)'(s^+)
=
g'(h_s(s))h_s'(s^+) \qquad \text{and}
\qquad (g\circ h_s)'(s^-)
=
g'(h_s(s))h_s'(s^-).
$$
Therefore, by \eqref{eq:bilinear-jump},
\begin{equation}
(g\circ h_s)'(s^+)-(g\circ h_s)'(s^-)
=
g'(h_s(s))
\left(
h_s'(s^+)-h_s'(s^-)
\right)
=
-2g'(h_s(s))
\sum_{k=1}^K\rho_k r_k(s)^2
<0.
\label{eq:G-jump}
\end{equation}
Thus, for every fixed \(s\), the function
$
t\mapsto G(\mathbf r(s),\mathbf r(t))
$
is smooth on \(\mathbb R\setminus\{s\}\) and has distinct left and
right derivatives at \(t=s\). Choose distinct points
$
s_1,\ldots,s_n\in\mathbb R.
$

We claim that the functions
$
t\mapsto G(\mathbf r(s_i),\mathbf r(t)),
\ 
i=1,\ldots,n,
$
are linearly independent. Suppose that
\begin{equation}
\sum_{i=1}^n
c_i G(\mathbf r(s_i),\mathbf r(t))
=
0
\qquad
\text{for every }t\in\mathbb R.
\label{eq:linear-dependence-assumption}
\end{equation}
Fix \(j\in\{1,\ldots,n\}\). Because the points
\(s_1,\ldots,s_n\) are distinct, for every \(i\neq j\) the function
$
t\mapsto G(\mathbf r(s_i),\mathbf r(t))
$
is smooth in a neighbourhood of \(t=s_j\). Hence its right and left
derivatives at \(s_j\) are equal. Taking the right derivative and
the left derivative of \eqref{eq:linear-dependence-assumption} at
\(t=s_j\), and subtracting, therefore yields
$$
c_j
\left[
\frac{d}{dt}
G(\mathbf r(s_j),\mathbf r(t))
\bigg|_{t=s_j^+}
-
\frac{d}{dt}
G(\mathbf r(s_j),\mathbf r(t))
\bigg|_{t=s_j^-}
\right]
=
0.
$$
By \eqref{eq:G-jump}, the quantity in brackets is strictly negative.
Thus
$
c_j=0.
$
Since \(j\) was arbitrary,
$
c_1=\cdots=c_n=0,
$ which proves the claimed linear independence.

Suppose now, toward a contradiction, that
~\eqref{eq:finite-bilinear} holds for some finite
\(d\). Substituting
$
\mathbf x=\mathbf r(s),
\
\mathbf y=\mathbf r(t),
$
gives
$$
G(\mathbf r(s),\mathbf r(t))
=
\boldsymbol\phi(\mathbf r(s))^\top
\mathbf B
\boldsymbol\psi(\mathbf r(t))
+
a(\mathbf r(s))
+
b(\mathbf r(t)).
$$
For fixed \(s\), write
$
\mathbf u(s)
=
\mathbf B^\top\boldsymbol\phi(\mathbf r(s))
\in\mathbb R^d.
$
The
$$
\boldsymbol\phi(\mathbf r(s))^\top
\mathbf B
\boldsymbol\psi(\mathbf r(t))
=
\sum_{\ell=1}^d
u_\ell(s)\psi_\ell(\mathbf r(t)).
$$
Consequently, as a function of \(t\),
$$
G(\mathbf r(s),\mathbf r(t))
\in
\operatorname{span}
\left\{
\psi_1(\mathbf r(t)),
\ldots,
\psi_d(\mathbf r(t)),
b(\mathbf r(t)),
1
\right\}.
$$
This vector space has dimension at most \(d+2\).

On the other hand, the preceding argument shows that for every
\(n\) and every choice of distinct \(s_1,\ldots,s_n\), the functions
$$
t\longmapsto G(\mathbf r(s_i),\mathbf r(t)),
\qquad
i=1,\ldots,n,
$$
are linearly independent. Choosing \(n>d+2\) gives a contradiction. Therefore, no representation of the form
\eqref{eq:finite-bilinear} exists.
\end{proof}

The theorem concerns the exact unsquared distances in
~\eqref{eq:mechanism}. Its proof uses their derivative
jump along the family in~\eqref{eq:bilinear-slice}.
Replacing the norm by a smooth approximation with a strictly
positive smoothing parameter changes the decoder and requires
a separate argument.

\section{Membership Perturbations and Channel Allocation}
\label{app:membership-response}

\begin{proof}[Proof of Theorem~\ref{thm:membership-response}]
Fix $t_2>t_1$ and write $\Delta t=t_2-t_1$.
Removing the $k$th coordinate from $\mathbf x(t)$ eliminates the perturbation before closure, so
\[
\mathcal C(\mathbf x(t)_{-k})
=
\mathcal C(\mathbf x_{-k}).
\]
Together with \eqref{eq:mechanism}, this gives
$$
D_k(\mathbf x(t),\mathbf y)
=
d_A\!\left(
\mathcal C(\mathbf x_{-k}),
\mathcal C(\mathbf y_{-k})
\right),
$$
so $D_k(\mathbf x(t),\mathbf y)$ is constant in $t$.
Now fix $\ell\in[K]\setminus{k}$ and define
$$
\mathbf c_\ell(t)
=
\operatorname{clr}\!\left(
\mathcal C(\mathbf x(t)_{-\ell})
\right)
-
\operatorname{clr}\!\left(
\mathcal C(\mathbf y_{-\ell})
\right).
$$
Then,
$
D_\ell(\mathbf x(t),\mathbf y)
=
\|\mathbf c_\ell(t)\|_2.
$
We next compute the change in $\mathbf c_\ell(t)$ between $t_1$ and
$t_2$. Write
$$
Z(t)
=
x_k e^t+\sum_{m\neq k}x_m.
$$
For every coordinate
$r\in[K]\setminus{\ell}$,
$$
\log x_r(t)
=
\log x_r
+
t\mathbf 1\{r=k\}
-
\log Z(t).
$$
Hence,
$$
\log x_r(t_2)-\log x_r(t_1)
=
\Delta t\,\mathbf 1\{r=k\}
-
\bigl(\log Z(t_2)-\log Z(t_1)\bigr).
$$
The average of these increments over the $K-1$ remaining coordinates is
$$
\frac{\Delta t}{K-1}
-
\bigl(\log Z(t_2)-\log Z(t_1)\bigr).
$$
Therefore, 
$$
\left[
\operatorname{clr}\!\left(
\mathcal C(\mathbf x(t_2)_{-\ell})
\right)
-
\operatorname{clr}\!\left(
\mathcal C(\mathbf x(t_1)_{-\ell})
\right)
\right]_r
=
\Delta t
\left(
\mathbf 1\{r=k\}
-
\frac{1}{K-1}
\right).
$$
Since the $\mathbf y_{-\ell}$ term in $\mathbf c_\ell(t)$ does not depend on
$t$, it follows that
$$
\mathbf c_\ell(t_2)-\mathbf c_\ell(t_1)
=
\Delta t\,\mathbf h_{\ell,k},
$$
where, for
$r\in[K]\setminus{\ell}$,
$
(h_{\ell,k})_r
=
\mathbf 1\{r=k\}
-
\frac{1}{K-1}.
$
The vector $\mathbf h_{\ell,k}$ has one coordinate equal to
$1-1/(K-1)$ and $K-2$ coordinates equal to $-1/(K-1)$. Thus
\begin{align}
\|\mathbf h_{\ell,k}\|_2^2
=
\left(1-\frac{1}{K-1}\right)^2
+
(K-2)\left(\frac{1}{K-1}\right)^2 
=
\frac{K-2}{K-1}=
\kappa_K^2.
\label{eq:complement-perturbation-norm}
\end{align}
By the reverse triangle inequality,
\begin{align}
\left|
D_\ell(\mathbf x(t_2),\mathbf y)
-
D_\ell(\mathbf x(t_1),\mathbf y)
\right|
&=
\left|
\|\mathbf c_\ell(t_2)\|_2
-
\|\mathbf c_\ell(t_1)\|_2
\right|
\notag\\
&\leq
\|\mathbf c_\ell(t_2)-\mathbf c_\ell(t_1)\|_2
\notag\\
&=
\kappa_K\Delta t.
\label{eq:complement-perturbation-bound}
\end{align}
For brevity, write
$
D_\ell(t)
=
D_\ell(\mathbf x(t),\mathbf y).
$
For $\ell\neq k$, the definition of $\mathbf x(t)$ gives
$$
\frac{x_k(t)}{x_\ell(t)}
=
e^t\frac{x_k}{x_\ell}.
$$
Consequently,
$$
\log\frac{x_k(t_2)}{x_\ell(t_2)}
-
\log\frac{x_k(t_1)}{x_\ell(t_1)}
=
\Delta t.
$$
Using~\eqref{eq:contrast} 
\begin{equation}
\log\frac{\omega_{k}(i,j)}{\omega_{ij,\ell}}
=\log\frac{z_{ik}z_{jk}}{z_{i\ell}z_{j\ell}}
-(D_{ij,k}-D_{ij,\ell}),\qquad k,\ell\in[K].
\label{eq:contrast}
\end{equation}

and the fact that
$D_k(\mathbf x(t),\mathbf y)$ is constant in $t$, we obtain
\begin{equation}
\log\frac{\omega_k(t_2)}{\omega_\ell(t_2)}
-
 \log\frac{\omega_k(t_1)}{\omega_\ell(t_1)}=
\Delta t
+
D_\ell(t_2)-D_\ell(t_1).
\label{eq:perturbed-channel-contrast}
\end{equation}
Combining this identity with
\eqref{eq:complement-perturbation-bound} gives
\begin{equation}
(1-\kappa_K)\Delta t
\leq
\log\frac{\omega_k(t_2)}{\omega_\ell(t_2)}
-
\log\frac{\omega_k(t_1)}{\omega_\ell(t_1)}
\leq
(1+\kappa_K)\Delta t.
\label{eq:contrast-increment-bound}
\end{equation}
Define
$$
R_k(t)
=
\sum_{\ell\neq k}
\frac{\omega_\ell(t)}{\omega_k(t)}
=
\frac{1-\omega_k(t)}{\omega_k(t)}.
$$
Rearranging \eqref{eq:contrast-increment-bound} and exponentiating gives,
for every $\ell\neq k$,
$$
e^{-(1+\kappa_K)\Delta t}
\frac{\omega_\ell(t_1)}{\omega_k(t_1)}
\leq
\frac{\omega_\ell(t_2)}{\omega_k(t_2)}
\leq
e^{-(1-\kappa_K)\Delta t}
\frac{\omega_\ell(t_1)}{\omega_k(t_1)}.
$$
Summing these inequalities over $\ell\neq k$ yields
\begin{equation}
e^{-(1+\kappa_K)\Delta t}R_k(t_1)
\leq
R_k(t_2)
\leq
e^{-(1-\kappa_K)\Delta t}R_k(t_1).
\label{eq:competing-allocation-bound}
\end{equation}
Finally,
$$
L_k(t)
=
\log\frac{\omega_k(t)}{1-\omega_k(t)}
=
-\log R_k(t).
$$
Taking logarithms in
\eqref{eq:competing-allocation-bound} and multiplying by $-1$ gives
$$
(1-\kappa_K)\Delta t
\leq
L_k(t_2)-L_k(t_1)
\leq
(1+\kappa_K)\Delta t,
$$
which is~\eqref{eq:membership-response}. Since
$$
\kappa_K
=
\sqrt{\frac{K-2}{K-1}}
<1,
$$
the lower bound is strictly positive whenever $t_2>t_1$. Thus
$L_k(t_2)>L_k(t_1)$. Since
$$
\omega_k(t)
=
\frac{e^{L_k(t)}}{1+e^{L_k(t)}}
$$
and the map $u\mapsto e^u/(1+e^u)$ is strictly increasing,
$
\omega_k(t_2)>\omega_k(t_1).
$
Therefore, $\omega_k(t)$ is strictly increasing in $t$.
\end{proof}

\paragraph{Target allocation and perturbation size.}
The channel values are positive and continuous in $t$,
so $L_k(t)$ is continuous. The lower bound in
~\eqref{eq:membership-response} implies
$L_k(t)\to+\infty$ as $t\to+\infty$.
Together with strict monotonicity, this gives a unique
$t_\star>0$ for every target
$w_\star\in(\omega_k(0),1)$.
Applying~\eqref{eq:membership-response}
with $t_1=0$ and $t_2=t_\star$ yields
\[
(1-\kappa_K)t_\star
\leq\Delta_\star
\leq(1+\kappa_K)t_\star,
\]
which rearranges to~\eqref{eq:membership-target}.

Finally,
\[
\operatorname{clr}(\mathbf x(t))
-\operatorname{clr}(\mathbf x)
=
t\left(\mathbf e_k-\frac1K\mathbf1_K\right).
\]
Taking its norm gives
$d_A(\mathbf x(t),\mathbf x)=|t|\sqrt{(K-1)/K}$.
Strict monotonicity means that the target is attained
exactly for $t\geq t_\star$, proving minimality along
the specified perturbation path. No optimisation over
other composition changes is asserted.
\section{Allocation, Removal, and Sensitivity}
\label{app:removal}

\paragraph{Probability allocation.}
Under~\eqref{eq:categorical}

\begin{equation}
\mathbb P(T_{ij}=0)=\frac1{1+\Lambda_{ij}},
\qquad
\mathbb P(T_{ij}=k)=\frac{\lambda_{ij,k}}{1+\Lambda_{ij}},
\quad k\in[K].
\label{eq:categorical}
\end{equation}

the categories $1,\ldots,K$
are mutually exclusive and exhaust the event $Y_{ij}=1$.
Marginalising, gives $p_{ij}=\Lambda_{ij}/(1+\Lambda_{ij})$ and
Bayes' rule gives $\omega_{ij,k}=\lambda_{ij,k}/\Lambda_{ij}$.
Consequently, $\pi_{ij,k}=p_{ij}\omega_{ij,k}$ and
$\sum_k\pi_{ij,k}=p_{ij}$. The latent assignment is not observed in
the binary adjacency. Its posterior is determined by the fitted model.

\begin{proof}[Proof of Theorem~\ref{thm:removal}]
Fix $(i,j)\in\mathcal P$ and $S\subseteq[K]$. Since
$
\omega_k(i,j)=\frac{\lambda_{ij,k}}{\Lambda_{ij}},
$
we have
$$
W_{ij}(S)
=
\sum_{k\in S}\omega_k(i,j)
=
\frac{1}{\Lambda_{ij}}
\sum_{k\in S}\lambda_{ij,k}.
$$
Removing the channels in $S$ therefore leaves total odds
$
\Lambda_{ij}^{(-S)}
=
\sum_{k\notin S}\lambda_{ij,k}
=
\Lambda_{ij}\bigl(1-W_{ij}(S)\bigr).
$
Hence,
$$
p_{ij}^{(-S)}
=
\frac{\Lambda_{ij}^{(-S)}}{1+\Lambda_{ij}^{(-S)}}
=
\frac{\Lambda_{ij}(1-W_{ij}(S))}
{1+\Lambda_{ij}(1-W_{ij}(S))}.
$$
Using
$
\Lambda_{ij}=\frac{p_{ij}}{1-p_{ij}},
$
we obtain
$$
p_{ij}^{(-S)}
=
\frac{p_{ij}(1-W_{ij}(S))}
{1-p_{ij}W_{ij}(S)}.
$$
Since $0<p_{ij}<1$ and $0\leq W_{ij}(S)\leq1$,
$$
1-p_{ij}W_{ij}(S)\geq1-p_{ij}>0.
$$
Therefore,
$$
p_{ij}-p_{ij}^{(-S)}
=
p_{ij}
-
\frac{p_{ij}(1-W_{ij}(S))}
{1-p_{ij}W_{ij}(S)}
=
\frac{p_{ij}(1-p_{ij})W_{ij}(S)}
{1-p_{ij}W_{ij}(S)},
$$
which proves~\eqref{eq:removal}.

For fixed $p_{ij}$ now, define
$$
\Delta(W)
=
\frac{p_{ij}(1-p_{ij})W}{1-p_{ij}W},
\qquad 0\leq W\leq1.
$$
Then,
$$
\Delta'(W)
=
\frac{p_{ij}(1-p_{ij})}
{(1-p_{ij}W)^2}
>0,
$$
so the decrease in edge probability is strictly increasing in $W$. Let
$
\omega_{(1)}(i,j)\geq\cdots\geq\omega_{(K)}(i,j)
$
be the channel allocations in nonincreasing order, as in the statement of the Theorem. For every
$S\subseteq[K]$ with $|S|=r$,
$$
W_{ij}(S)
=
\sum_{k\in S}\omega_k(i,j)
\leq
\sum_{k=1}^r\omega_{(k)}(i,j).
$$
Since $\Delta(W)$ is strictly increasing, the decrease
$p_{ij}-p_{ij}^{(-S)}$ is maximized by removing channels corresponding
to
$
\omega_{(1)}(i,j),\ldots,\omega_{(r)}(i,j).
$

Finally, let $0<p_\star<p_{ij}$. Since
$1-p_{ij}W_{ij}(S)>0$, we have
$$
\begin{aligned}
p_{ij}^{(-S)}\leq p_\star
&\quad\Longleftrightarrow\quad
\frac{p_{ij}(1-W_{ij}(S))}
{1-p_{ij}W_{ij}(S)}
\leq p_\star\\
&\quad\Longleftrightarrow\quad
p_{ij}-p_\star
\leq
p_{ij}(1-p_\star)W_{ij}(S)\\
&\quad\Longleftrightarrow\quad
W_{ij}(S)
\geq
\frac{p_{ij}-p_\star}
{p_{ij}(1-p_\star)}.
\end{aligned}
$$
For every subset $S\subseteq[K]$ with $|S|=r$,
$$
W_{ij}(S)
\leq
\sum_{k=1}^r\omega_{(k)}(i,j).
$$
Thus a subset of $r$ channels can satisfy
$p_{ij}^{(-S)}\leq p_\star$ if and only if
$$
\sum_{k=1}^r\omega_{(k)}(i,j)
\geq
\frac{p_{ij}-p_\star}
{p_{ij}(1-p_\star)}.
$$
The smallest such $r$ is therefore
$$
r_\star
=
\min\left\{
r\in[K]:
\sum_{k=1}^r\omega_{(k)}(i,j)
\geq
\frac{p_{ij}-p_\star}
{p_{ij}(1-p_\star)}
\right\},
$$
which proves~\eqref{eq:minimal-removal}.
\end{proof}

\paragraph{Retained allocation and partial attenuation.}
For a proper subset $S$, the remaining channel values sum to
$\Lambda(1-W_S)>0$. Normalising them gives
$\omega_k^{(-S)}=\omega_k/(1-W_S)$ for $k\notin S$.
The retained vector is a composition over the surviving channels.
When represented in $K$ coordinates, removed entries are zero.

More generally, choose attenuation factors
$\mathbf t=(t_1,\ldots,t_K)^\top\in[0,1]^K$ and set
$\lambda_k^{(\mathbf t)}=t_k\lambda_k$, keeping the original
parameters fixed. Define $\rho=\sum_k t_k\omega_k$.
Then
\begin{equation}
p^{(\mathbf t)}=\frac{p\rho}{1-p+p\rho},
\qquad
\omega_k^{(\mathbf t)}=\frac{t_k\omega_k}{\rho}\quad(\rho>0).
\label{eq:attenuation}
\end{equation}
These formulas follow from $\Lambda^{(\mathbf t)}=\Lambda\rho$.
When $\rho=0$, the edge probability is zero and a conditional
allocation given an edge is undefined. Taking $t_k=0$ on $S$ and
$t_k=1$ elsewhere recovers channel removal.

For a single removed channel, direct subtraction also gives
\begin{equation}
p-p^{(-\{k\})}
=\frac{\lambda_k}{(1+\Lambda)(1+\Lambda-\lambda_k)}
=\frac{(1-p)\pi_k}{1-\pi_k}.
\label{eq:single-removal}
\end{equation}
The allocation $\pi_k$ is a categorical probability.
The removal effect includes the change in the denominator.

\subsection{Local Sensitivity}
\label{app:sensitivity}

Define $\mathbf h=(\log\lambda_1,\ldots,\log\lambda_K)^\top$.
Then $\log\{p/(1-p)\}=\operatorname{LSE}(\mathbf h)$.
Differentiating with respect to $h_k$, holding the other entries fixed,
gives $\partial\operatorname{LSE}(\mathbf h)/\partial h_k=\omega_k$.
Differentiating the logistic map gives the second identity in~\eqref{eq:sensitivity} \begin{equation}
\frac{\partial\,\operatorname{logit}(p)}
{\partial\log\lambda_k}
=
\omega_k,
\qquad
\frac{\partial p}{\partial\log\lambda_k}
=
p(1-p)\omega_k.
\label{eq:sensitivity}
\end{equation}

One may also treat the distances as separate inputs to
$h_k=\gamma_i+\gamma_j+\log z_{ik}+\log z_{jk}-D_k$.
At fixed memberships, activities, and other distance inputs,
\begin{equation}
\frac{\partial\log\{p/(1-p)\}}{\partial D_k}=-\omega_k,
\qquad
\frac{\partial p}{\partial D_k}=-p(1-p)\omega_k.
\label{eq:distance-sensitivity}
\end{equation}
These are derivatives of the final probability calculation.
The full model constrains the distances through the same node
compositions, so independently changing a distance need not correspond
to a node perturbation. Along any differentiable parameter path,
the total derivative is
$\mathrm d\log\{p/(1-p)\}=\sum_k\omega_k\,\mathrm d\log\lambda_k$,
which includes the effect on every channel.

\section{Training Objective and Numerical Evaluation}
\label{app:training}

The training adjacency
$\mathbf A^{\mathrm{tr}}=(a^{\mathrm{tr}}_{ij})\in\{0,1\}^{N\times N}$
is symmetric with zero diagonal. Its positive and zero pairs are
$\mathcal E_{\mathrm{tr}}=\{(i,j)\in\mathcal P:a^{\mathrm{tr}}_{ij}=1\}$
and
$\mathcal E_0=\mathcal P\setminus\mathcal E_{\mathrm{tr}}$,
with $m=|\mathcal E_{\mathrm{tr}}|>0$ and
$U=|\mathcal E_0|=\binom N2-m>0$.

\paragraph{Prior.}
The mean activity is $\bar\gamma=N^{-1}\sum_i\gamma_i$, with
$\beta=2\bar\gamma$ and
$\mathbf g=\boldsymbol\gamma-\bar\gamma\mathbf1_N$.
Then $\boldsymbol\gamma=(\beta/2)\mathbf1_N+\mathbf g$ and
$\mathbf1_N^\top\mathbf g=0$.
These are an equivalent representation of the activity parameters.
We use the Gaussian penalty
\begin{equation}
\mathcal R(\boldsymbol\theta)
=\frac{\|\mathbf C\|_F^2}{2s_c^2}
+\frac{\|\mathbf g\|_2^2}{2s_g^2}
+\frac{w_\beta(\beta-\mu_\beta)^2}{2s_\beta^2},
\label{eq:prior}
\end{equation}
where $\|\mathbf C\|_F^2=\sum_{i=1}^N\sum_{k=1}^K c_{ik}^2$.
The scales $s_c,s_g,s_\beta>0$, weight $w_\beta>0$, and location
$\mu_\beta\in\mathbb R$ are fixed hyperparameters.
The Gaussian priors on $\mathbf C$ and $\mathbf g$ are defined on their
respective sum-zero subspaces.

\paragraph{Case-control loss.}
Each update includes all $m$ positive pairs and $B\geq1$ independent,
uniform draws from $\mathcal E_0$. The resulting multiset is $\mathcal B$,
with repeated draws counted separately. The objective minimised during training is
\begin{equation}
\widehat{\mathcal L}(\boldsymbol\theta;\mathcal B)
=-\frac1m\left[
\sum_{(i,j)\in\mathcal E_{\mathrm{tr}}}\log p_{ij}
+\frac UB\sum_{(i,j)\in\mathcal B}\log(1-p_{ij})\right]
+\frac{\mathcal R(\boldsymbol\theta)}m.
\label{eq:training-loss}
\end{equation}
Here $p_{ij}$ depends on $\boldsymbol\theta$ through
~\eqref{eq:channels} and \eqref{eq:likelihood}

\begin{equation}
p_{ij}:=\mathbb P(Y_{ij}=1)=\frac{\Lambda_{ij}}{1+\Lambda_{ij}},
\qquad
\lambda_{ij,k}
=\frac{\mathbb P(T_{ij}=k)}{\mathbb P(T_{ij}=0)},
\label{eq:likelihood}
\end{equation}

\begin{equation}
\lambda_{ij,k}
=e^{\gamma_i+\gamma_j}M_k(\mathbf z_i,\mathbf z_j)
=e^{\gamma_i+\gamma_j}z_{ik}z_{jk}e^{-D_{ij,k}},
\qquad k\in[K].
\label{eq:channels}
\end{equation}

The factor $U/B$ makes the sampled zero term unbiased for its full sum.
The prior is included once per update. Node coordinates and activities
are optimised together, subject to $\mathbf C\mathbf1_K=\mathbf0_N$;
the categorical assignments are marginalised in the likelihood.

\paragraph{Unbiasedness and complexity.}
The full regularised objective for the specified training adjacency is
\begin{equation}
\mathcal L(\boldsymbol\theta)
=-\frac1m\left[
\sum_{(i,j)\in\mathcal E_{\mathrm{tr}}}\log p_{ij}
+\sum_{(i,j)\in\mathcal E_0}\log(1-p_{ij})\right]
+\frac{\mathcal R(\boldsymbol\theta)}m.
\label{eq:full-training-loss}
\end{equation}
Let $(I_b,J_b)$, $b=1,\ldots,B$, be the independent uniform controls.
For any real-valued function $f$ on $\mathcal E_0$,
\[
\mathbb E\!\left[\frac UB\sum_{b=1}^B f(I_b,J_b)\right]
=\frac UB\sum_{b=1}^B\frac1U
\sum_{(i,j)\in\mathcal E_0}f(i,j)
=\sum_{(i,j)\in\mathcal E_0}f(i,j).
\]
Applying this to $f(i,j)=\log(1-p_{ij})$ proves
$\mathbb E[\widehat{\mathcal L}]=\mathcal L$ at fixed parameters.
At differentiable parameter values the finite sums give the same
unbiasedness for the gradients.
Given the sampled pairs, computing the likelihood and its gradients costs
$O((m+B)K)$. Rowwise softmax and the full prior add $O(NK)$, giving
$O((N+m+B)K)$ per update, or $O((N+m)K)$ when $B$ is proportional to $m$.
Using $K=D+1$, the general update cost is equivalently
$O((N+m+B)(D+1))$.
These bounds concern loss and gradient evaluation; sampling cost depends on its implementation.

\paragraph{Evaluation in log space.}
For each node, $\log z_{ik}=c_{ik}-\operatorname{LSE}(\mathbf c_i)$.
Compute $h_{ij,k}=\gamma_i+\gamma_j+\log z_{ik}+\log z_{jk}-D_{ij,k}$
and $\ell_{ij}=\operatorname{LSE}(\mathbf h_{ij})$, where
$\mathbf h_{ij}=(h_{ij,1},\ldots,h_{ij,K})^\top$.
Then
$\log p_{ij}=-\operatorname{softplus}(-\ell_{ij})$ and
$\log(1-p_{ij})=-\operatorname{softplus}(\ell_{ij})$, with
$\operatorname{softplus}(x)=\log(1+e^x)$.
Stable log-sum-exp and softplus implementations avoid forming large odds
or subtracting probabilities close to one.

\section{Synthetic Recovery Study}
\label{app:synthetic}
We test whether fitted memberships and channel allocations recover the parameters that generated a graph.

\begin{table}[htbp]
\centering\small
\caption{Realised synthetic graphs (largest connected component; mean$\pm$sd over the five graphs of each setting). Target: expected mean degree set by bisection before the component is taken.}
\label{tab:synth-graphs}
\begin{tabular}{@{}llccc@{}}
\toprule
Generator & Target degree & $N$ & $|E|$ & Mean degree \\
\midrule
Channel & 8 & 4,701{\scriptsize$\pm$24} & 20,004{\scriptsize$\pm$209} & 8.51{\scriptsize$\pm$0.09} \\
Channel & 16 & 4,897{\scriptsize$\pm$6} & 39,939{\scriptsize$\pm$288} & 16.31{\scriptsize$\pm$0.13} \\
Distance & 16 & 4,865{\scriptsize$\pm$6} & 39,861{\scriptsize$\pm$234} & 16.39{\scriptsize$\pm$0.11} \\
\bottomrule
\end{tabular}
\end{table}

\paragraph{Generative process.}
For each node $i\in[N]$ a dominant archetype is drawn as $d_{i}\sim\mathrm{Unif}([K])$ and
\begin{equation}
\tilde{\mathbf z}_i\sim\mathrm{Dir}\big(\alpha_0\mathbf 1_K+\alpha_1\mathbf e_{d_i}\big),\qquad
\mathbf c_i=s\,\frac{\operatorname{clr}(\tilde{\mathbf z}_i)}{\sigma},\qquad
\mathbf z_i=\operatorname{softmax}(\mathbf c_i),
\label{eq:synth-memberships}
\end{equation}
where $\sigma$ is the root mean square of all CLR coordinates, so that $s$ sets the membership sharpness. Activities
are $\gamma_i=\tilde\gamma_i+\beta/2$ with $\tilde\gamma_i\sim\mathcal N(0,\sigma_\gamma^2)$. Edges are drawn
independently, $Y_{ij}\sim\mathrm{Bern}(p_{ij})$, from one of four generators:
\begin{align}
    \text{channel:}\quad & \lambda_{ij,k}=e^{\gamma_i+\gamma_j}z_{ik}z_{jk}e^{-D_{ij,k}}\ \text{(~\eqref{eq:channels})},\\
    \text{distance:}\quad & \operatorname{logit}p_{ij}=\gamma_{i}+\gamma_{j}-d_{A}(\mathbf z_{i},\mathbf z_{j}),\\
    \text{product:}\quad & \lambda_{ij,k}=e^{\gamma_i+\gamma_j}z_{ik}z_{jk},\\
    \text{product}\times\text{full:}\quad & \lambda_{ij,k}=e^{\gamma_i+\gamma_j}z_{ik}z_{jk}e^{-d_A(\mathbf z_i,\mathbf z_j)},
\end{align}
with $p_{ij}=\Lambda_{ij}/(1+\Lambda_{ij})$ for the three channel-based generators. The channel generator is ACE's
likelihood and the distance generator AICoG's. The offset $\beta$ is set by bisection so that the expected mean degree
over all $N$ nodes equals $\bar d$. For every edge, a channel is drawn as $T_{ij}\mid Y_{ij}=1\sim\mathrm{Cat}(\boldsymbol\omega_{ij})$
under the generator's own posterior, which is the Hadamard closure $\mathbf q_{ij}$ for the two product generators; the
distance generator has no channels, and its labels, drawn under the channel form, serve only as a reference. We keep
the largest connected component, hold out half of the edges, chosen uniformly among the edges outside a random spanning
tree so that the training graph stays connected, and sample as many non-edges uniformly within the component. We use
$N=5000$, $K=4$, $s=2$, $\alpha_0=0.7$, $\alpha_1=3$, $\sigma_\gamma=0.6$ and $\bar d\in\{8,16\}$;
Table~\ref{tab:synth-graphs} reports the realised graphs. The main study uses the channel and distance generators, and
the mechanism ablation (Appendix~\ref{app:ablation}) one graph from each of the four at $\bar d=16$.

\paragraph{Design.}
In the main study, one set of memberships and activities are drawn and used to generate five graphs per setting, such that the planted truth is identical across graphs, and differences only reflect edge sampling and the split. In the supplementary study, each of the five graphs per setting is generated from independently drawn memberships and activities. ACE, AICoG and DC-MMSBM are fitted to each graph with five random restarts, where the fit with the lowest training objective is kept. Furthermore, ACE is also fitted once per channel graph at $\bar d=16$ started from the planted memberships as a reference.

\paragraph{Metrics.}
Membership recovery is measured by the mean $\ell_1$ distance between fitted and planted compositions after matching
archetypes with the Hungarian algorithm on the $\ell_1$ cost, and by the Bayesian normalised mutual information (BNMI)
between the soft membership matrices, which needs no matching. Channel recovery is evaluated for ACE on the held-out
edges of channel graphs, as the top-1 agreement between $\arg\max_k\hat\omega_{ij,k}$ and $\arg\max_k\omega_{ij,k}$
after matching, and as the BNMI between the fitted allocations and the drawn channels. Because the draws are noisy, the
BNMI of the planted allocations against the same draws serves as a ceiling (oracle).

\begin{table}[t]
\centering\small
\caption{Synthetic recovery, main study: one set of planted memberships, five graphs per setting ($N=5000$, $K=4$), each fit the best of five random restarts by training objective; mean$\pm$sd over graphs. Aligned: after the best rotation, reflection and translation of the fitted CLR coordinates onto the planted ones (an upper bound). Top-1 and BNMI draw: channel recovery on held-out edges; parentheses: oracle BNMI of the planted allocations. Bold as in Table~\ref{tab:synth-main}.}
\label{tab:synth-main-full}
\begin{adjustbox}{max width=\textwidth}
\begin{tabular}{lllccccccc}
\toprule
Generator & Degree & Model & ROC $\uparrow$ & $\ell_1$ $\downarrow$ & $\ell_1$ aligned $\downarrow$ & BNMI $\uparrow$ & Restart agreement $\uparrow$ & Top-1 $\uparrow$ & BNMI draw (oracle) $\uparrow$ \\
\midrule
Channel & 8 & ACE & \textbf{.757}{\scriptsize$\pm$.010} & \textbf{.845}{\scriptsize$\pm$.011} & \textbf{.714}{\scriptsize$\pm$.035} & \textbf{.271}{\scriptsize$\pm$.029} & \textbf{.265}{\scriptsize$\pm$.041} & .497{\scriptsize$\pm$.014} & .172{\scriptsize$\pm$.021} (.659) \\
 &  & AICoG & .730{\scriptsize$\pm$.010} & 1.036{\scriptsize$\pm$.057} & .874{\scriptsize$\pm$.035} & .173{\scriptsize$\pm$.018} & .102{\scriptsize$\pm$.015} & -- & -- \\
 &  & DC-MMSBM & .627{\scriptsize$\pm$.004} & 1.275{\scriptsize$\pm$.035} & 1.225{\scriptsize$\pm$.060} & .027{\scriptsize$\pm$.014} & .010{\scriptsize$\pm$.002} & -- & -- \\
\midrule
Channel & 16 & ACE & .853{\scriptsize$\pm$.002} & \textbf{.507}{\scriptsize$\pm$.036} & \textbf{.459}{\scriptsize$\pm$.008} & \textbf{.607}{\scriptsize$\pm$.020} & \textbf{.723}{\scriptsize$\pm$.039} & .762{\scriptsize$\pm$.037} & .419{\scriptsize$\pm$.030} (.661) \\
 &  & AICoG & .850{\scriptsize$\pm$.001} & .785{\scriptsize$\pm$.203} & .512{\scriptsize$\pm$.009} & .494{\scriptsize$\pm$.061} & .609{\scriptsize$\pm$.022} & -- & -- \\
 &  & DC-MMSBM & .782{\scriptsize$\pm$.006} & .983{\scriptsize$\pm$.038} & .928{\scriptsize$\pm$.031} & .300{\scriptsize$\pm$.027} & .229{\scriptsize$\pm$.043} & -- & -- \\
 &  & ACE, planted start & .857{\scriptsize$\pm$.002} & .427{\scriptsize$\pm$.010} & .426{\scriptsize$\pm$.010} & .672{\scriptsize$\pm$.015} & -- & .833{\scriptsize$\pm$.008} & .489{\scriptsize$\pm$.011} (.661) \\
\midrule
Distance & 16 & ACE & .838{\scriptsize$\pm$.002} & .613{\scriptsize$\pm$.090} & \textbf{.497}{\scriptsize$\pm$.007} & .536{\scriptsize$\pm$.024} & \textbf{.661}{\scriptsize$\pm$.015} & -- & -- \\
 &  & AICoG & .840{\scriptsize$\pm$.001} & .786{\scriptsize$\pm$.152} & .509{\scriptsize$\pm$.003} & .470{\scriptsize$\pm$.044} & .590{\scriptsize$\pm$.018} & -- & -- \\
 &  & DC-MMSBM & .775{\scriptsize$\pm$.003} & 1.004{\scriptsize$\pm$.071} & .938{\scriptsize$\pm$.068} & .248{\scriptsize$\pm$.028} & .191{\scriptsize$\pm$.048} & -- & -- \\
\bottomrule
\end{tabular}
\end{adjustbox}
\end{table}

\begin{table}[t]
\centering\small
\caption{Synthetic recovery, supplementary study: as Table~\ref{tab:synth-main-full}, but every graph is generated from independently drawn memberships and activities.}
\label{tab:synth-supp}
\begin{adjustbox}{max width=\textwidth}
\begin{tabular}{lllccccccc}
\toprule
Generator & Degree & Model & ROC $\uparrow$ & $\ell_1$ $\downarrow$ & $\ell_1$ aligned $\downarrow$ & BNMI $\uparrow$ & Restart agreement $\uparrow$ & Top-1 $\uparrow$ & BNMI draw (oracle) $\uparrow$ \\
\midrule
Channel & 8 & ACE & \textbf{.757}{\scriptsize$\pm$.008} & \textbf{.813}{\scriptsize$\pm$.038} & \textbf{.709}{\scriptsize$\pm$.022} & \textbf{.277}{\scriptsize$\pm$.023} & \textbf{.248}{\scriptsize$\pm$.051} & .519{\scriptsize$\pm$.051} & .187{\scriptsize$\pm$.021} (.650) \\
 &  & AICoG & .717{\scriptsize$\pm$.009} & 1.013{\scriptsize$\pm$.069} & .916{\scriptsize$\pm$.031} & .156{\scriptsize$\pm$.023} & .083{\scriptsize$\pm$.016} & -- & -- \\
\midrule
Channel & 16 & ACE & .851{\scriptsize$\pm$.004} & \textbf{.505}{\scriptsize$\pm$.023} & \textbf{.464}{\scriptsize$\pm$.011} & \textbf{.603}{\scriptsize$\pm$.020} & \textbf{.689}{\scriptsize$\pm$.021} & .764{\scriptsize$\pm$.025} & .415{\scriptsize$\pm$.026} (.653) \\
 &  & AICoG & .847{\scriptsize$\pm$.003} & .857{\scriptsize$\pm$.084} & .522{\scriptsize$\pm$.005} & .469{\scriptsize$\pm$.021} & .625{\scriptsize$\pm$.026} & -- & -- \\
 &  & ACE, planted start & .855{\scriptsize$\pm$.003} & .433{\scriptsize$\pm$.008} & .432{\scriptsize$\pm$.008} & .661{\scriptsize$\pm$.012} & -- & .828{\scriptsize$\pm$.007} & .478{\scriptsize$\pm$.012} (.653) \\
\midrule
Distance & 16 & ACE & .836{\scriptsize$\pm$.003} & .662{\scriptsize$\pm$.089} & .503{\scriptsize$\pm$.012} & .508{\scriptsize$\pm$.034} & \textbf{.665}{\scriptsize$\pm$.013} & -- & -- \\
 &  & AICoG & .839{\scriptsize$\pm$.001} & .764{\scriptsize$\pm$.101} & .513{\scriptsize$\pm$.007} & .463{\scriptsize$\pm$.024} & .571{\scriptsize$\pm$.056} & -- & -- \\
\bottomrule
\end{tabular}
\end{adjustbox}
\end{table}

\paragraph{Identifiability and alignment.}
A likelihood that depends on the coordinates only through distances, such as AICoG's and the distance generator's, is invariant under every orthogonal map of the CLR coordinates, whereas ACE's likelihood is not invariant under general orthogonal maps, although permutations of the archetypes still leave it unchanged. The matched $\ell_1$ and BNMI therefore measure recovery including orientation. To separate orientation from the configuration itself, we also map the fitted CLR coordinates onto the planted ones by the best rotation, reflection and translation in the sum-zero subspace (orthogonal Procrustes) and recompute both measures. The map uses the truth, so aligned values are an upper bound on what any post-hoc
alignment could achieve. On distance graphs the planted orientation cannot be identified from data by any model, so only aligned values are compared there. Restart agreement is the mean pairwise BNMI between the memberships of the five restarts on a graph; it compares fits with each other and needs no truth.

\paragraph{Results.}
Tables~\ref{tab:synth-main-full} and~\ref{tab:synth-supp} report the full results, and Table~\ref{tab:synth-graphs}
the realised graphs. At $\bar d=8$, ACE recovers the planted memberships more closely than AICoG before and after
alignment ($\ell_1$ 0.85 against 1.04, aligned 0.71 against 0.87), although recovery is well below that at $\bar d=16$
(BNMI 0.27 against 0.61) and restarts agree less (0.27 against 0.72). AICoG's restarts differ mainly by orientation. On held-out edges, ACE's dominant channel matches the planted one on 76\% of edges (83\% from the
planted start), and its BNMI with the drawn channels is 0.42 against an oracle of 0.66. The DC-MMSBM, fitted by maximum
likelihood without a prior, is furthest from the truth, and its restarts disagree (0.01--0.23) as its near-hard
memberships settle in different partitions; at $\bar d=8$ it also predicts held-out edges poorly (ROC 0.63). The
supplementary study reproduces every ordering between ACE and AICoG. Individual entries differ by at most 0.07, the
largest being AICoG's unaligned $\ell_1$ at $\bar d=16$, which also varies most across graphs.

\clearpage
\section{Mechanism Ablation}
\label{app:ablation}
All mechanisms share activities, prior, initialisation and training. Table~\ref{tab:ablation} uses five spectral runs
per cell, as Table~\ref{tab:lp}; the prior comparison and the synthetic study use 25 random-initialisation seeds per
cell, grouped into five repetitions of five, each keeping the seed with the lowest training objective.

\begin{table}[htbp]
\centering\small
\caption{Mechanism ablation on real graphs ($D=8$, AUC-ROC, mean of five runs). All mechanisms share activities, prior, initialisation and training.}
\label{tab:ablation}
\begin{tabular}{@{}lccccc@{}}
\toprule
Mechanism & AstroPh & GrQc & HepTh & Cora & DBLP \\
\midrule
$z_{ik}z_{jk}$ & .936 & .895 & .868 & .805 & .893 \\
$e^{-d_A}$ & .975 & .959 & .929 & .833 & .966 \\
$z_{ik}z_{jk}\,e^{-d_A}$ & .976 & .955 & .924 & .825 & .964 \\
$z_{ik}z_{jk}\,e^{-D_{ij,k}}$ (ACE) & .975 & .953 & .920 & .825 & .962 \\
\bottomrule
\end{tabular}
\end{table}

\begin{table}[htbp]
\centering
\caption{ACE against AICoG's distance mechanism fitted within ACE's pipeline (AUC-ROC, mean of five runs).}
\label{tab:ablation-distance}
\setlength{\tabcolsep}{3.2pt}
\resizebox{\textwidth}{!}{%
\begin{tabular}{lcccccccccccccccccccc}
\toprule
 & \multicolumn{4}{c}{\textit{AstroPh}} & \multicolumn{4}{c}{\textit{GrQc}} & \multicolumn{4}{c}{\textit{HepTh}} & \multicolumn{4}{c}{\textit{Cora}} & \multicolumn{4}{c}{\textit{DBLP}} \\
\cmidrule(lr){2-5}\cmidrule(lr){6-9}\cmidrule(lr){10-13}\cmidrule(lr){14-17}\cmidrule(lr){18-21}
Dimension ($D$) & 8 & 16 & 32 & 64 & 8 & 16 & 32 & 64 & 8 & 16 & 32 & 64 & 8 & 16 & 32 & 64 & 8 & 16 & 32 & 64 \\
\midrule
ACE & .975 & .982 & .986 & .987 & .953 & .958 & .960 & .962 & .920 & .928 & .933 & .935 & .825 & .826 & .835 & .834 & .962 & .967 & .969 & .970 \\
Distance only & .975 & .982 & .986 & .987 & .959 & .962 & .963 & .964 & .929 & .937 & .938 & .939 & .833 & .838 & .836 & .834 & .966 & .970 & .971 & .971 \\
\bottomrule
\end{tabular}}
\end{table}

\begin{table}[htbp]
\centering\small
\caption{Mechanism ablation with and without the Gaussian prior ($D=8$, AUC-ROC). Each entry: mean$\pm$sd over five repetitions, each the best of five random restarts by training objective.}
\label{tab:ablation-prior}
\begin{tabular}{@{}lcccc@{}}
\toprule
& \multicolumn{2}{c}{GrQc} & \multicolumn{2}{c}{HepTh} \\
\cmidrule(lr){2-3}\cmidrule(lr){4-5}
Mechanism & prior & no prior & prior & no prior \\
\midrule
$z_{ik}z_{jk}$ & .893{\scriptsize$\pm$.002} & .898{\scriptsize$\pm$.004} & .863{\scriptsize$\pm$.002} & .850{\scriptsize$\pm$.002} \\
$e^{-d_A}$ & .958{\scriptsize$\pm$.001} & .945{\scriptsize$\pm$.002} & .925{\scriptsize$\pm$.001} & .908{\scriptsize$\pm$.002} \\
$z_{ik}z_{jk}\,e^{-d_A}$ & .953{\scriptsize$\pm$.002} & .943{\scriptsize$\pm$.002} & .920{\scriptsize$\pm$.001} & .909{\scriptsize$\pm$.002} \\
$z_{ik}z_{jk}\,e^{-D_{ij,k}}$ (ACE) & .952{\scriptsize$\pm$.001} & .940{\scriptsize$\pm$.002} & .915{\scriptsize$\pm$.001} & .905{\scriptsize$\pm$.002} \\
\bottomrule
\end{tabular}
\end{table}

\begin{table}[htbp]
\centering\small
\caption{Mechanism ablation on synthetic graphs ($N=5000$, $K=4$, mean degree 16), one graph per generating mechanism. Mean$\pm$sd over five repetitions, each the best of five random restarts. Aligned: after the best orthogonal map onto the planted coordinates. Top-1: share of held-out edges whose fitted dominant channel matches the generator's.}
\label{tab:ablation-synth}
\begin{adjustbox}{max width=\textwidth}
\begin{tabular}{@{}llccccc@{}}
\toprule
Generator & Fitted mechanism & ROC $\uparrow$ & $\ell_1$ $\downarrow$ & $\ell_1$ aligned $\downarrow$ & BNMI $\uparrow$ & Top-1 $\uparrow$ \\
\midrule
product & $z_{ik}z_{jk}$ & .722{\scriptsize$\pm$.001} & .602{\scriptsize$\pm$.004} & .602{\scriptsize$\pm$.004} & .480{\scriptsize$\pm$.006} & .738{\scriptsize$\pm$.003} \\
 & $e^{-d_A}$ & .692{\scriptsize$\pm$.002} & .846{\scriptsize$\pm$.077} & .702{\scriptsize$\pm$.014} & .258{\scriptsize$\pm$.041} & -- \\
 & $z_{ik}z_{jk}\,e^{-d_A}$ & .692{\scriptsize$\pm$.002} & .743{\scriptsize$\pm$.068} & .690{\scriptsize$\pm$.007} & .297{\scriptsize$\pm$.043} & .633{\scriptsize$\pm$.073} \\
 & $z_{ik}z_{jk}\,e^{-D_{ij,k}}$ (ACE) & .677{\scriptsize$\pm$.004} & .878{\scriptsize$\pm$.067} & .753{\scriptsize$\pm$.027} & .211{\scriptsize$\pm$.034} & .473{\scriptsize$\pm$.070} \\
\midrule
distance & $z_{ik}z_{jk}$ & .813{\scriptsize$\pm$.001} & .706{\scriptsize$\pm$.038} & .613{\scriptsize$\pm$.013} & .458{\scriptsize$\pm$.016} & -- \\
 & $e^{-d_A}$ & .845{\scriptsize$\pm$.000} & .708{\scriptsize$\pm$.150} & .475{\scriptsize$\pm$.002} & .511{\scriptsize$\pm$.049} & -- \\
 & $z_{ik}z_{jk}\,e^{-d_A}$ & .847{\scriptsize$\pm$.000} & .822{\scriptsize$\pm$.063} & .480{\scriptsize$\pm$.002} & .477{\scriptsize$\pm$.018} & -- \\
 & $z_{ik}z_{jk}\,e^{-D_{ij,k}}$ (ACE) & .838{\scriptsize$\pm$.002} & .611{\scriptsize$\pm$.082} & .501{\scriptsize$\pm$.004} & .530{\scriptsize$\pm$.030} & -- \\
\midrule
product $\times$ full & $z_{ik}z_{jk}$ & .857{\scriptsize$\pm$.000} & .396{\scriptsize$\pm$.001} & .396{\scriptsize$\pm$.001} & .781{\scriptsize$\pm$.001} & .922{\scriptsize$\pm$.001} \\
 & $e^{-d_A}$ & .886{\scriptsize$\pm$.000} & .666{\scriptsize$\pm$.181} & .324{\scriptsize$\pm$.000} & .662{\scriptsize$\pm$.088} & -- \\
 & $z_{ik}z_{jk}\,e^{-d_A}$ & .890{\scriptsize$\pm$.000} & .334{\scriptsize$\pm$.022} & .312{\scriptsize$\pm$.001} & .810{\scriptsize$\pm$.010} & .920{\scriptsize$\pm$.015} \\
 & $z_{ik}z_{jk}\,e^{-D_{ij,k}}$ (ACE) & .881{\scriptsize$\pm$.001} & .732{\scriptsize$\pm$.044} & .340{\scriptsize$\pm$.002} & .645{\scriptsize$\pm$.015} & .592{\scriptsize$\pm$.040} \\
\midrule
product $\times$ complement & $z_{ik}z_{jk}$ & .814{\scriptsize$\pm$.001} & .520{\scriptsize$\pm$.022} & .508{\scriptsize$\pm$.011} & .606{\scriptsize$\pm$.019} & .801{\scriptsize$\pm$.017} \\
 & $e^{-d_A}$ & .852{\scriptsize$\pm$.000} & .784{\scriptsize$\pm$.103} & .467{\scriptsize$\pm$.001} & .521{\scriptsize$\pm$.032} & -- \\
 & $z_{ik}z_{jk}\,e^{-d_A}$ & .855{\scriptsize$\pm$.000} & .884{\scriptsize$\pm$.076} & .475{\scriptsize$\pm$.001} & .488{\scriptsize$\pm$.012} & .455{\scriptsize$\pm$.069} \\
 & $z_{ik}z_{jk}\,e^{-D_{ij,k}}$ (ACE) & .854{\scriptsize$\pm$.001} & .474{\scriptsize$\pm$.031} & .447{\scriptsize$\pm$.009} & .633{\scriptsize$\pm$.020} & .793{\scriptsize$\pm$.029} \\
\bottomrule
\end{tabular}
\end{adjustbox}
\end{table}

\clearpage
\section{Explanation Analysis on Real Graphs}
\label{app:explanations}
All statistics use the best $K=9$ link-prediction fit per graph and its held-out edges, unless stated otherwise. The
effective number of channels of an edge is $\exp\!\big(-\sum_k\omega_k(i,j)\log\omega_k(i,j)\big)$, which is 1 when one
channel carries the whole allocation and $K$ when all carry the same.

\input{tables/explanation_stats}

\input{tables/edge_example}
\paragraph{A worked edge.}
~\eqref{eq:contrast} splits the log-ratio of two allocations into a shared-membership term and a complement term, and Table~\ref{tab:edge-example} shows both on one held-out edge of Cora. Channel 6 has the larger shared membership, by a factor of 2.1, hence the closure $\mathbf q_{ij}$ of the shared memberships gives it 0.55 of the edge against 0.26 for channel 8. The endpoints agree much more closely outside channel 8 than outside channel 6 ($D_{ij,8}=2.58$ against $3.93$), and this reverses the order, since $\log(\omega_8/\omega_{6})=-0.74-(-1.35)=0.61$ combines $-0.74$ from the shared memberships with $+1.35$ from the complement distance, such that channel 8 takes 0.60 of the allocation and channel 6 0.33. The edge is explained by the archetype whose shared membership survives the comparison of everything else, not by shared membership alone. Both channels contribute to the predicted probability, $\pi_{ij,8}=1.4\times10^{-3}$ and $\pi_{ij, 6}=0.8\times10^{-3}$ of $p_{ij}=2.4\times10^{-3}$.

\begin{figure}[t]
\centering
\includegraphics[width=\linewidth]{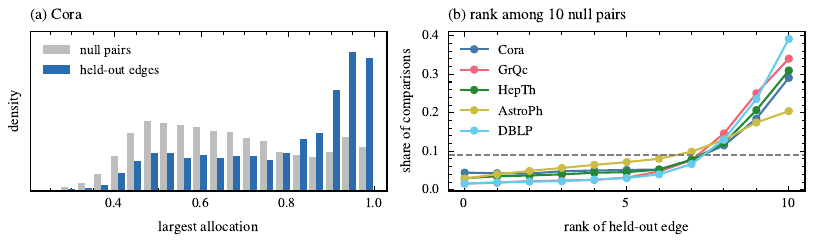}
\caption{Concentration against degree-matched null pairs. (a) Largest allocation of held-out edges and of null pairs
on Cora. (b) Rank of each held-out edge among its ten null pairs (dotted: chance).}
\label{fig:concentration-null}
\end{figure}

\paragraph{Concentration against a null.}
Null pairs keep one endpoint of a held-out edge and replace the other by one of ten nodes of similar training degree (Table~\ref{tab:explanation-stats}, Figure~\ref{fig:concentration-null}). Real edges are sharper. Their median largest allocation is 0.82--0.92 against 0.64--0.66, and a held-out edge is sharper than all ten of its null pairs in 20--39\% of comparisons, against 9\% by chance. The dominant channel of a null pair matches the real edge's in 47--54\% of cases (chance 12--13\%), as expected when the kept endpoint belongs mainly to one archetype, but the most common dominant channel among the null pairs differs from the real edge's in 30--41\% of cases, so the explanation depends on both endpoints. Uniformly drawn partners give the same conclusions.

\input{tables/lost_links_cora}

\paragraph{Lost links on Cora.}
Table~\ref{tab:lost-links-cora} gives the numbers behind Figure~\ref{fig:explanations}c. The labelled graph is fitted on all its edges without labels, all pairs are scored, and $\tau$ is set so that the predicted links equal the observed edges in number.

\begin{figure}[t]
\centering
\includegraphics[width=\linewidth]{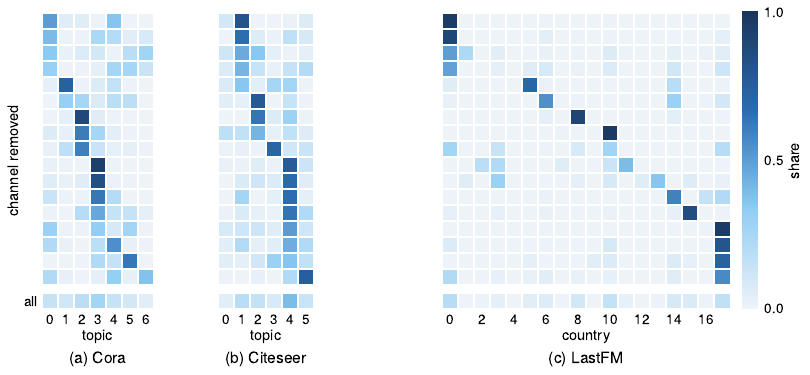}
\caption{Class shares among the endpoints of predicted links lost when one channel is removed, at $K=17$ on the three labelled graphs (full-graph fits without labels; one row per channel, ordered by majority class; bottom row: all predicted links).}
\label{fig:lost-links-labelled}
\end{figure}
\input{tables/lost_links_labelled}

\paragraph{Lost links on all labelled graphs.}
Figure~\ref{fig:lost-links-labelled} and Table~\ref{tab:lost-links-labelled} repeat the analysis on Cora, Citeseer and LastFM at $K=17$. On every graph the links lost when one channel is removed are dominated by one class, whose share among their endpoints is 30--94\% on Cora, 36--81\% on Citeseer and 28--98\% on LastFM, against 3--27\%, 5--40\% and 0--19\% among the links that remain, and this class is over-represented among the lost links for all but one of the 51 channels. The channels cover all seven Cora topics, five of six Citeseer topics and ten of the LastFM countries (Table~\ref{tab:lost-links-labelled}).

\begin{figure}[t]
\centering
\includegraphics[width=\linewidth]{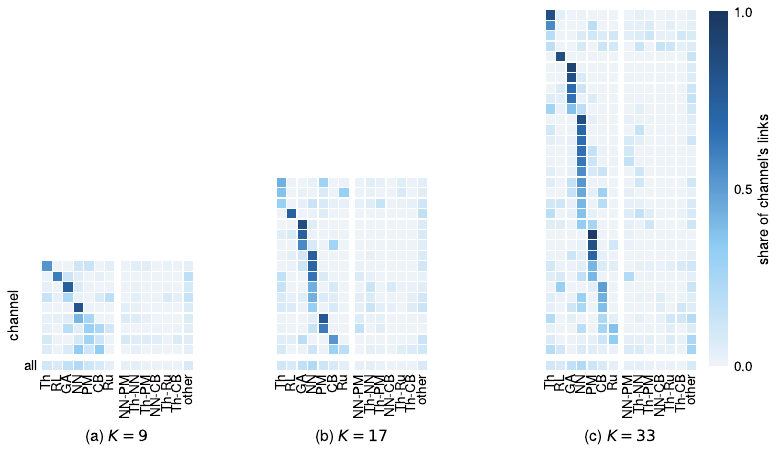}
\caption{Topic-pair composition of each channel on Cora at $K=9$, 17 and 33. Rows: channels, ordered by their dominant
pair; within-topic pairs left of the gap; bottom row: all edges.}
\label{fig:cora-topic-pairs}
\end{figure}
\input{tables/cora_channel_topics}

\paragraph{Topic pairs by channel.}
To see what each channel connects, we weight the topic pair of every observed Cora edge by its allocation, at
$K=9$, 17 and 33 (Figure~\ref{fig:cora-topic-pairs}, Table~\ref{tab:cora-channel-topics}). Although 80\% of Cora's
edges join nodes of the same topic, so that every channel is mostly within-topic, each channel concentrates on one
particular topic, at a median 3.5--3.7 times that pair's share of all edges. As $K$ grows the channels are rebuilt
rather than split, with a median similarity of 0.36--0.37 to the closest channel at the next smaller $K$, although most keep that
channel's topic (14 of 17 and 21 of 33).

\section{Relational Structure Across Membership Ranks}
\label{app:rank-structure}

For node $i$, let $k_i^{(r)}$ denote the archetype occupying the
$r$th largest component of $\mathbf z_i$. At each rank we quantify
within- versus between-archetype connectivity by
\[
\eta_r=
P(Y_{ij}=1\mid k_i^{(r)}=k_j^{(r)})
\big/
P(Y_{ij}=1\mid k_i^{(r)}\neq k_j^{(r)}).
\]
To separate lower-rank structure from associations induced by dominant
membership, we stratify node pairs by the unordered dominant-archetype
pair $\{k_i^{(1)},k_j^{(1)}\}$ and compute a Mantel--Haenszel adjusted
risk ratio. As a conditional null, for $r>1$ we permute $k_i^{(r)}$
within groups sharing the same dominant archetype. This preserves the
association between lower-rank and dominant memberships while removing
residual association with connectivity. Figure~\ref{fig:rank_structure}
reports the raw enrichment, the dominant-pair-adjusted enrichment, and
the 95\% permutation-null interval across ranks.

\section{Counterfactuals Against Refitting}
\label{app:refit}
For each of the nine channels of the best $K=9$ fit on Cora, GrQc and HepTh, the training edges whose dominant channel is $k$ are removed and the model is refitted three times from scratch with the same protocol, keeping the fit with lowest training objective. After removal these pairs are no longer training edges, and therefore the refitted model may sample them as non-edges and sees them as zeros rather than missing under the convention of Appendix~\ref{app:experimental_details}. As a control, the same number of random training edges is removed and the model refitted in the same way. Held-out edges are never removed, and all changes are measured on them against the original fit. Hit edges are the 10\% of held-out edges whose log-probability the refit lowers most. The closed form assigns each held-out edge the change in log-probability that Theorem~\ref{thm:removal} predicts when the channel is removed from the original fit. The DC-MMSBM is tested in the same manner with its own attribution, the largest role marginal of the edge posterior, and its closed form sets the removed role's row and column of the block matrix to zero.

\input{tables/refit}

\begin{figure}[p]
\centering
\includegraphics[width=\linewidth]{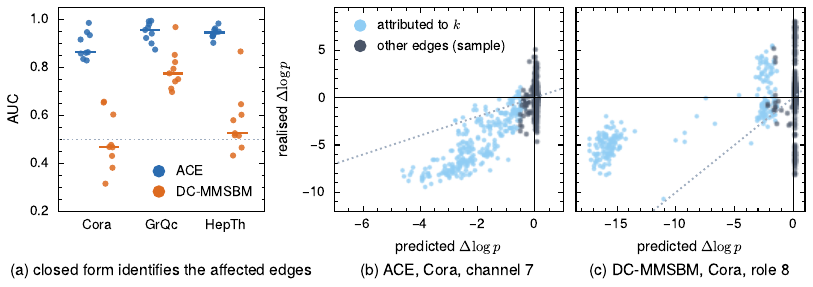}\\[1em]
\includegraphics[width=\linewidth]{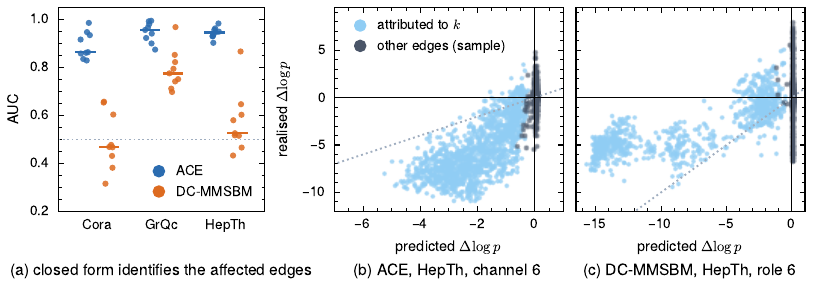}
\caption{As Figure~\ref{fig:refit}, for Cora (top) and HepTh (bottom).}
\label{fig:refit-cora-hepth}
\end{figure}

\paragraph{Results.}
Table~\ref{tab:refit} reports the medians over channels or roles. The results show that ACE's refits rarely contradict the closed form. Only 2--3\% of attributed edges gain probability, and at most 0.5\% of the other held-out edges move by more than 5 in log-probability, against 9.5--17\% and 9--16\% for the DC-MMSBM. The closed form ranks the size of the change only moderately (per-edge Spearman correlation 0.25--0.28), hence it identifies which edges are affected more reliably than by how much. The DC-MMSBM's closed form predicts a drop of 7.2--10.8 on attributed edges against a realised drop of 2.9--4.7, a collapse the refit does not deliver. Figure~\ref{fig:refit-cora-hepth} shows the Cora and HepTh versions of Figure~\ref{fig:refit}.

\section{Membership Interventions}
\label{app:interventions}
We use the full-graph fits of labelled Cora at $K=9$, fitted without labels. The nodes are split at random into two halves. Each archetype is assigned the majority topic of the first-half nodes it dominates; the interventions, their candidate links and each archetype's purity (the share of the second-half nodes it dominates that carry its topic) use the second half. We select 300 second-half nodes of degree at least two and shift each towards every archetype whose topic differs from its own, along~\eqref{eq:membership-perturbation} with $t\in\{0,0.5,\dots,4\}$. This gives 2,201 interventions, 1,220 of them towards topic-pure archetypes, whose purity exceeds one half.

\input{tables/interventions}

\paragraph{Theorem~\ref{thm:membership-response} and predictions.}
On every existing link of every intervened node, the allocation log-odds of the targeted channel rise between consecutive perturbations at a rate within the bounds of~\eqref{eq:membership-response}, with no violation in 61,116 link-steps, and the bracket of~\eqref{eq:membership-target} contains the perturbation needed for an allocation of 0.5 on all 3,406 edges checked (Table~\ref{tab:interventions}). The redirection of predicted links is weaker for archetypes that are not topic-pure, whose topic's share rises from 7.3\% to 21.0\% (base rate 17.8\%), consistent with their weaker alignment with a single topic.

\begin{figure}[t]
\centering
\includegraphics[width=\linewidth]{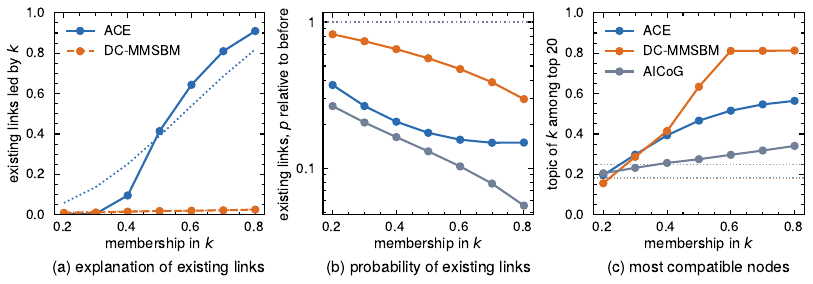}
\caption{The three models at matched membership, for topic-pure archetypes the node starts below 0.15. (a) Share of the node's existing links whose dominant channel (ACE) or role (\textsc{DC-MMSBM}) is the targeted archetype, with the mean allocation to it dotted. (b) Probability of the existing links relative to before the intervention. (c) Targeted topic among the 20 most compatible candidates of degree at most five, ranked without activities, with base rates dotted.}
\label{fig:intervention-comparison}
\end{figure}

\paragraph{Comparison with AICoG and the DC-MMSBM.}
Any compositional model can be intervened on. To compare the models at the same change in membership, we raise a node's membership in a topic-pure archetype it starts below 0.15 to $z_{ik}=w$, and rank candidates of degree at most five by the membership part of each model's score, without activities, so that popularity plays no role (Figure~\ref{fig:intervention-comparison}). All three models redirect the most compatible nodes towards the archetype's topic. At $z_{ik}=0.8$, the \textsc{DC-MMSBM} does so most (81\% of the top 20, against 56\% for ACE and 34\% for \textsc{AICoG}), but it needs a far larger perturbation to reach that membership (median $t=10.5$, against 4.9 for ACE and 6.9 for \textsc{AICoG}). Only ACE's explanation of the node's existing links follows the intervention. The targeted archetype becomes the dominant channel on 91\% of them for ACE, against 3\% for the \textsc{DC-MMSBM}, whose role posterior barely moves (mean allocation 2.7\%, against 82\% for ACE); \textsc{AICoG} has no per-edge allocation. Any compositional model can thus redirect predictions, but only ACE states in advance how the intervention changes each edge's explanation, and by how much.

%% file: tables/classification.tex
\begin{table}[htbp]
\centering
\caption{Node classification, micro-F1 (mean over runs). Every model is fitted on the full graph without labels; its memberships in centred log-ratio coordinates are fixed features for a multinomial logistic regression and for $k$-nearest neighbours, on the same 40/10/50 stratified split. Under kNN the distance is the Aitchison distance between the fitted compositions.}
\label{tab:classification}
\setlength{\tabcolsep}{3.2pt}
\begin{tabular}{lcccccccccccc}
\toprule
 & \multicolumn{4}{c}{\textit{Cora}} & \multicolumn{4}{c}{\textit{Citeseer}} & \multicolumn{4}{c}{\textit{LastFM}} \\
\cmidrule(lr){2-5}\cmidrule(lr){6-9}\cmidrule(lr){10-13}
Dimension ($D$) & 8 & 16 & 32 & 64 & 8 & 16 & 32 & 64 & 8 & 16 & 32 & 64 \\
\midrule
\multicolumn{13}{@{}l}{\emph{Logistic regression}} \\
\quad\textsc{ACE} & \underline{.767} & \underline{.783} & \underline{.798} & \underline{.811} & \underline{.653} & .\underline{656} & \underline{.681} & \underline{.722} & \underline{.849} & \underline{.856} & \underline{.863} & \underline{.865} \\
\quad\textsc{AICoG} & \textbf{.773} & \textbf{.806} & \textbf{.827} & \textbf{.831} & \textbf{.680} & \textbf{.702} & \textbf{.719} & \textbf{.734} & \textbf{.857} & \textbf{.867} & \textbf{.870} & \textbf{.871} \\
\quad\textsc{MMSBM} & .387 & .581 & .735 & .782 & .495 & .590 & .643 & .689 & .496 & .702 & .787 & .834 \\
\midrule
\multicolumn{13}{@{}l}{\emph{$k$-nearest neighbours}} \\
\quad\textsc{ACE} & \underline{.835} & \underline{.841} & \underline{.843} & \textbf{.842} & \textbf{.742} & \textbf{.749} & \underline{.743} & \underline{.742} & \underline{.863} & \underline{.863} & \underline{.867} & \underline{.866} \\
\quad\textsc{AICoG} & \textbf{.844} & \textbf{.845} & \textbf{.845} & \underline{.840} & \underline{.741} & \underline{.744} & \textbf{.745} & \textbf{.744} & \textbf{.867} & \textbf{.870} & \textbf{.871} & \textbf{.872} \\
\quad\textsc{MMSBM} & .304 & .379 & .440 & .442 & .414 & .421 & .435 & .457 & .316 & .323 & .359 & .394 \\
\bottomrule
\end{tabular}
\end{table}

%% file: tables/explanation_stats.tex
\begin{table}[htbp]
\centering\small
\caption{Explanation statistics on held-out edges ($K=9$, best-objective fit per graph). Null pairs keep one endpoint of a held-out edge and replace the other by one of 10 random nodes, of similar training degree or drawn uniformly. Largest allocations, reassigned allocation and share of the bound are medians; the effective number of channels is a mean. Chance: probability that two held-out edges share the dominant channel.}
\label{tab:explanation-stats}
\begin{tabular}{@{}lccccc@{}}
\toprule
 & Cora & GrQc & HepTh & AstroPh & DBLP \\
\midrule
\multicolumn{6}{@{}l}{\emph{Concentration}} \\
\quad Effective number of channels & 2.16 & 1.78 & 2.03 & 2.05 & 1.73 \\
\quad Largest allocation & 0.85 & 0.91 & 0.87 & 0.82 & 0.92 \\
\quad Same dominant channel by chance & 0.11 & 0.13 & 0.12 & 0.12 & 0.12 \\
\addlinespace
\multicolumn{6}{@{}l}{\emph{Degree-matched null}} \\
\quad Largest allocation of null pairs & 0.64 & 0.64 & 0.64 & 0.66 & 0.65 \\
\quad Real edge sharper than null pairs & 0.71 & 0.87 & 0.78 & 0.72 & 0.87 \\
\quad Same dominant channel as real edge & 0.52 & 0.53 & 0.50 & 0.47 & 0.54 \\
\quad Differs from kept endpoint's usual channel & 0.41 & 0.31 & 0.35 & 0.34 & 0.30 \\
\addlinespace
\multicolumn{6}{@{}l}{\emph{Random-partner null}} \\
\quad Largest allocation of null pairs & 0.60 & 0.62 & 0.61 & 0.64 & 0.62 \\
\quad Real edge sharper than null pairs & 0.74 & 0.87 & 0.79 & 0.75 & 0.88 \\
\quad Same dominant channel as real edge & 0.53 & 0.65 & 0.58 & 0.54 & 0.62 \\
\quad Differs from kept endpoint's usual channel & 0.33 & 0.18 & 0.26 & 0.29 & 0.19 \\
\addlinespace
\multicolumn{6}{@{}l}{\emph{Relation to the Hadamard closure $\mathbf q_{ij}$}} \\
\quad Reassigned, $\tfrac12\|\boldsymbol\omega_{ij}-\mathbf q_{ij}\|_1$ & 0.055 & 0.013 & 0.030 & 0.029 & 0.019 \\
\quad Dominant channel changed & 0.11 & 0.05 & 0.09 & 0.07 & 0.05 \\
\bottomrule
\end{tabular}
\end{table}

%% file: tables/edge_example.tex
\begin{table}[htbp]
\centering\small
\caption{Channels of one held-out edge of Cora at $K=9$ (nodes 206 and 676, $p=0.00237$), ordered by allocation. Shared membership $z_{ik}z_{jk}$, complement distance $D_{ij,k}$, the closure $\mathbf q_{ij}$ of the shared memberships, the allocation $\boldsymbol\omega_{ij}$ and the probability contribution $\pi_{ij,k}$. Among the held-out edges the model predicts and whose leading channel differs from the closure's, this is the one with the median reallocation $\|\boldsymbol\omega_{ij}-\mathbf q_{ij}\|_1$ among those whose leading channel is ahead of the runner-up by at least $e^{0.4}$.}
\label{tab:edge-example}
\begin{tabular}{@{}cccccc@{}}
\toprule
Channel $k$ & $z_{ik}z_{jk}$ & $D_{ij,k}$ & $q_{ij,k}$ & $\omega_k(i,j)$ & $\pi_{ij,k}$ \\
\midrule
8 & 0.0186 & 2.58 & 0.260 & 0.604 & 0.00143 \\
6 & 0.0391 & 3.93 & 0.546 & 0.329 & 0.00078 \\
3 & 0.00667 & 4.49 & 0.093 & 0.032 & 7.56e-05 \\
4 & 0.00266 & 4.51 & 0.037 & 0.013 & 2.98e-05 \\
0 & 0.0027 & 4.53 & 0.038 & 0.012 & 2.95e-05 \\
5 & 0.00111 & 4.31 & 0.016 & 0.006 & 1.52e-05 \\
1 & 0.000339 & 4.37 & 0.005 & 0.002 & 4.34e-06 \\
2 & 0.000389 & 4.51 & 0.005 & 0.002 & 4.33e-06 \\
7 & 1.97e-05 & 4.53 & 0.000 & 0.000 & 2.15e-07 \\
\bottomrule
\end{tabular}
\end{table}

%% file: tables/lost_links_cora.tex
\begin{table}[htbp]
\centering\small
\caption{Links lost when one channel is removed on Cora ($K=9$, full-graph fit without labels; as many predicted links as observed edges). Majority topic among the endpoints of the lost links, its share among them and among the endpoints of the surviving links, and the share of lost links within one topic. Rows as in Figure~\ref{fig:explanations}c.}
\label{tab:lost-links-cora}
\begin{tabular}{@{}clcccc@{}}
\toprule
Channel & Majority topic & Links lost & Share, lost & Share, surviving & Lost within one topic \\
\midrule
6 & Theory & 553 & 63\% & 8\% & 88\% \\
7 & Reinforcement learning & 676 & 74\% & 2\% & 83\% \\
3 & Genetic algorithms & 731 & 83\% & 8\% & 86\% \\
4 & Neural networks & 673 & 92\% & 16\% & 90\% \\
5 & Neural networks & 551 & 53\% & 23\% & 79\% \\
1 & Probabilistic methods & 515 & 42\% & 12\% & 94\% \\
8 & Probabilistic methods & 626 & 39\% & 12\% & 58\% \\
0 & Case-based & 435 & 41\% & 6\% & 95\% \\
2 & Rule learning & 542 & 30\% & 2\% & 65\% \\
\bottomrule
\end{tabular}
\end{table}

%% file: tables/lost_links_labelled.tex
\begin{table}[htbp]
\centering\small
\caption{Links lost when one channel is removed, per labelled graph (full-graph fits without labels; as many predicted links as observed edges). Share of the majority class among the endpoints of each channel's lost links and among those of its surviving links: median over channels (range). Enriched: channels whose majority class has a larger share among lost than among surviving links.}
\label{tab:lost-links-labelled}
\begin{adjustbox}{max width=\textwidth}
\begin{tabular}{@{}lcccccccc@{}}
\toprule
Graph & $K$ & Predicted links & Observed & Within one class & Classes covered & Share, lost & Share, surviving & Enriched \\
\midrule
Cora & 9 & 5,069 & 61\% & 82\% & 7/7 & 53\% (30\%--92\%) & 8\% (2\%--23\%) & 9/9 \\
Cora & 17 & 5,069 & 70\% & 81\% & 7/7 & 55\% (30\%--94\%) & 13\% (3\%--27\%) & 17/17 \\
Citeseer & 17 & 3,668 & 70\% & 74\% & 5/6 & 64\% (36\%--81\%) & 18\% (5\%--40\%) & 16/17 \\
LastFM & 17 & 27,806 & 62\% & 92\% & 10/18 & 70\% (28\%--98\%) & 10\% (0\%--19\%) & 17/17 \\
\bottomrule
\end{tabular}
\end{adjustbox}
\end{table}

%% file: tables/cora_channel_topics.tex
\begin{table}[htbp]
\centering\small
\caption{What each channel connects on Cora (full-graph fits without labels). Per $K$: channels whose dominant topic pair lies within one topic, topics covered by them, and medians over channels of the dominant pair's share of the channel's links, its lift over the pair's share of all edges, and the channel's within-topic share (all edges: 0.80). Parent: the most similar channel at the next smaller $K$; similarity is the cosine of their allocations over the same edges, and parent topic counts the channels whose dominant pair is their parent's.}
\label{tab:cora-channel-topics}
\begin{tabular}{@{}lccccccc@{}}
\toprule
$K$ & Within-topic & Topics & Dominant share & Lift & Within share & Parent sim. & Parent topic \\
\midrule
9 & 9/9 & 6 & 0.41 & 3.7 & 0.83 & -- & -- \\
17 & 17/17 & 6 & 0.57 & 3.5 & 0.82 & 0.36 & 14/17 \\
33 & 33/33 & 7 & 0.52 & 3.5 & 0.84 & 0.37 & 21/33 \\
\bottomrule
\end{tabular}
\end{table}

%% file: tables/refit.tex
\begin{table}[htbp]
\centering\small
\caption{Counterfactuals against refitting ($K=9$). For each channel (ACE) or role (DC-MMSBM), the training edges attributed to it are removed and the model refitted; changes in $\log p$ are measured on held-out edges, which are never removed. Hit edges: the 10\% of held-out edges the refit lowers most. Median over the nine components of each graph; parentheses: range over components.}
\label{tab:refit}
\begin{tabular}{@{}lccc@{}}
\toprule
 & Cora & GrQc & HepTh \\
\midrule
\multicolumn{4}{@{}l}{\textit{ACE}} \\
Held-out edges attributed to $k$, after refit & $-$4.51 & $-$6.92 & $-$5.53 \\
Other held-out edges, after refit & $-$.064 & $-$.020 & $-$.020 \\
Attributed edges, random removal & $-$.532 & $-$.452 & $-$.530 \\
Other edges, random removal & $-$.595 & $-$.462 & $-$.518 \\
Attributed edges, closed form & $-$2.03 & $-$2.11 & $-$2.06 \\
AUC, closed form identifies hit edges & .864 (.829--.986) & .956 (.874--.995) & .946 (.903--.983) \\
AUC, ranked by change under random removal & .580 & .546 & .554 \\
Hit edges attributed to $k$ & .736 & .841 & .812 \\
Attributed edges whose probability rises & .019 & .019 & .032 \\
Other edges moving by more than 5 & .001 & .002 & .005 \\
Spearman, closed form vs refit & .279 & .253 & .265 \\
\midrule
\multicolumn{4}{@{}l}{\textit{DC-MMSBM}} \\
Held-out edges attributed to $k$, after refit & $-$2.88 & $-$4.67 & $-$3.08 \\
Other held-out edges, after refit & .027 & $-$.083 & $-$.119 \\
Attributed edges, closed form & $-$9.38 & $-$10.81 & $-$7.21 \\
AUC, closed form identifies hit edges & .469 (.315--.657) & .775 (.698--.968) & .526 (.433--.867) \\
Hit edges attributed to $k$ & .319 & .529 & .287 \\
Attributed edges whose probability rises & .167 & .095 & .142 \\
Other edges moving by more than 5 & .160 & .088 & .099 \\
\bottomrule
\end{tabular}
\end{table}

%% file: tables/interventions.tex
\begin{table}[htbp]
\centering\small
\caption{Membership interventions on labelled Cora ($K=9$, full-graph fits without labels). Top: Theorem~\ref{thm:membership-response} and Equation~\ref{eq:membership-target} for ACE. Middle: topics of the node's 20 most probable new links before ($t=0$) and after ($t=4$) the intervention; topic-pure archetypes are those whose dominant nodes are mostly one topic. Bottom: the three models at matched membership $z_{ik}=0.8$ after the intervention, for topic-pure archetypes the node starts below $0.15$, with candidates of degree at most 5 ranked without activities.}
\label{tab:interventions}
\begin{adjustbox}{max width=\textwidth}
\begin{tabular}{@{}lcccc@{}}
\toprule
\multicolumn{5}{@{}l}{\emph{Theorem~\ref{thm:membership-response} and Equation~\ref{eq:membership-target} (ACE)}} \\
Interventions (node, archetype) & \multicolumn{4}{c}{2,201 (1,220 topic-pure)} \\
Link-steps checked against Equation~\ref{eq:membership-response}, violations & \multicolumn{4}{c}{61,116, 0} \\
Edges with target inside the bracket ($w^\star=0.5$) & \multicolumn{4}{c}{3,406 of 3,406} \\
\midrule
\multicolumn{5}{@{}l}{\emph{Topics of the most probable new links (ACE)}} \\
Archetypes & Target topic, $t=0$ & Target topic, $t=4$ & Base rate & Own topic, $t=0\to4$ \\
Topic-pure ($n=1{,}220$) & 8.9\% & 49.2\% & 18.4\% & 60.7\% $\to$ 28.5\% \\
Other ($n=981$) & 7.3\% & 21.0\% & 17.8\% & 60.3\% $\to$ 34.7\% \\
All ($n=2{,}201$) & & & & 60.5\% $\to$ 31.3\% \\
\midrule
\multicolumn{5}{@{}l}{\emph{Matched membership $z_{ik}=0.8$, 1,029 candidates}} \\
Model & Existing links now led by $k$ & Allocation to $k$ & Target topic (base rate) & Median $t$ \\
ACE & 91.0\% & 81.9\% & 56.4\% (18.5\%) & 4.9 \\
AICoG & -- & -- & 34.1\% (24.9\%) & 6.9 \\
DC-MMSBM & 2.6\% & 2.7\% & 81.3\% (18.0\%) & 10.5 \\
\bottomrule
\end{tabular}
\end{adjustbox}
\end{table}